\documentclass[11pt]{article}
\usepackage[margin=1in]{geometry}
\usepackage[T1]{fontenc}
\usepackage{lmodern,microtype,amsmath,amssymb,amsthm,mathtools,booktabs,enumitem,float,caption}
\usepackage[round,authoryear]{natbib}
\usepackage[hidelinks]{hyperref}
\newtheorem{theorem}{Theorem}
\newtheorem{proposition}[theorem]{Proposition}
\newtheorem{corollary}[theorem]{Corollary}
\newtheorem{lemma}[theorem]{Lemma}
\theoremstyle{definition}

\theoremstyle{remark}
\newtheorem{remark}[theorem]{Remark}
\floatstyle{ruled}\newfloat{algorithm}{tbp}{loa}\floatname{algorithm}{Algorithm}
\newcommand{\R}{\mathbb{R}}\newcommand{\E}{\mathbb{E}}\renewcommand{\P}{\mathbb{P}}
\newcommand{\T}{^{\top}}\newcommand{\inv}{^{-1}}\newcommand{\ind}{\mathbf{1}}
\newcommand{\N}{\mathcal{N}}\newcommand{\GP}{\mathcal{GP}}\newcommand{\cD}{\mathcal{D}}
\DeclareMathOperator{\tr}{tr}\DeclareMathOperator{\Var}{Var}\DeclareMathOperator{\Cov}{Cov}
\DeclareMathOperator{\diag}{diag}\DeclareMathOperator{\KL}{KL}
\newcommand{\ovl}[1]{\overline{#1}}
\newcommand{\Rraw}{\hat R_{\mathrm{raw}}}
\setlist{itemsep=2pt,topsep=4pt}
\title{Gaussian Process Covariances for the Prediction Error of Boosted Trees}
\author{Agus Sudjianto\\ \small KnowlytiX.ai \and Aijun Zhang\\ \small StatSoft.org}
\date{December 2026}
\begin{document}
\maketitle

\begin{abstract}
\noindent
Gradient-boosted trees do not report how far a prediction may be from the regression function or how errors at different inputs are related. We model the error of a fitted boosted model as a Gaussian process whose mean is the boosted prediction, whose scale comes from held-out residuals after a noise variance is removed, and whose covariance shape is supplied separately. Boosting through fixed trees and then back through them in reverse order is a block symmetric Gauss--Seidel sweep. It is therefore exactly a Gaussian process posterior mean at every input, with explicit prior and posterior covariances. Because CatBoost computes the forward half of this sweep once its splits are chosen, the covariance can be attached to a fitted CatBoost model. For the scale, the cancellation of shared noise known from comparing models by cross-validation, applied to held-out residuals and a noise estimate from trees grown without the response, gives a consistency condition under second moments. In our synthetic, plasmode and real-data experiments, covariances from the fitted CatBoost trees track the error of a single model better than adversarial forest kernels and small ensembles, and about as well as large ensembles at a fraction of the cost. Intervals from a boosting variant built for inference undercover, because its error is mostly bias. No shape captures the systematic part of the error, the noise estimate fails when trees grown without the response cannot represent the regression function, and for intervals on the response a model of the noise variance matters more than the error covariance.
\end{abstract}


\section{Introduction}\label{sec:intro}
Gradient boosting with decision trees \citep{friedman2001}, in implementations such as XGBoost \citep{chen2016}, LightGBM \citep{ke2017} and CatBoost \citep{prokhorenkova2018}, is among the most accurate methods for regression on tabular data \citep{grinsztajn2022}. A fitted boosted model returns a point prediction $m(x)$ of the regression function $f(x)=\E[Y\mid X=x]$. It does not say how far $m(x)$ may be from $f(x)$, and it says nothing about how the errors $f(x)-m(x)$ at different inputs are related. The second question matters whenever predictions are combined. The error of an average of predictions over a region, a portfolio or a group of customers depends on the covariances of the pointwise errors, and these cannot be recovered from pointwise intervals.

Existing tools answer neighbouring questions. Prediction intervals for a new response, from distributional boosting \citep{duan2020,sprangers2021} or from conformal calibration \citep{papadopoulos2002,vovk2005,lei2018,romano2019}, describe $Y$ rather than $f$, and they combine the error in $f$ with the noise. Ensembles, including bootstrap ensembles and the virtual ensembles of CatBoost \citep{malinin2021}, estimate how much $m$ varies over training samples. They require repeated fits and they do not see the systematic part of the error, which repeats from one training sample to the next. Frequentist limit theory gives confidence intervals for $f$ from modified, non-adaptive versions of boosting \citep{zhou2022,fang2025}, and Bayesian additive regression trees \citep{chipman2010} give a posterior for $f$ from a different model. Kernel views of trees \citep{davies2014,scornet2016} and the result of \citet{ustimenko2023}, under which a randomized form of boosting converges to a Gaussian process posterior mean, suggest another route: treat the error of an ordinary boosted model as a Gaussian process.

We study an error model with three separately estimated parts. The boosted model supplies the mean. Held-out residuals, with a noise variance removed, supply the overall size of the error. A positive semidefinite covariance function supplies its shape, that is, which inputs have larger errors and which errors move together. We do not assume that any particular shape is right. We treat the shape as a hypothesis and compare it with the actual covariance of the error over repeated training samples.

The paper makes four contributions. The first is an explicit Gaussian process representation of boosting with fixed trees (Theorem~\ref{thm:frb}). Boosting through $T$ given trees and then back through them in reverse order is one block symmetric Gauss--Seidel sweep on the normal equations of the leaf values. Because that sweep is symmetric, it gives the posterior mean of a Gaussian model at every input after finitely many steps, with the prior precision equal to the remainder matrix of the symmetric splitting. The ingredients are classical: the correspondence between symmetric smoothers and Gaussian priors \citep{buja1989,hastie2000}, and between Gauss--Seidel sweeps and Gibbs scans \citep{roberts1997,fox2017}. What we add is the explicit prior on the leaf values of a boosted model, the identity at inputs outside the training set, and the resulting posterior covariance, which splits into the sampling covariance of the predictions and a term for their bias (Corollary~\ref{cor:decomp}). The second contribution connects this result to CatBoost. With squared-error loss and the default settings on a CPU, CatBoost computes the forward half of the sweep once its splits are chosen, which we verify numerically. The reverse pass can therefore be written into a fitted CatBoost model by changing its leaf values, and the posterior covariance can be computed from the trees of the fitted model. The third contribution is a theory for the scale. The held-out residuals and a noise estimate from trees grown without the response share their largest fluctuations, and these cancel (Theorem~\ref{thm:cancel}). The same mechanism explains why cross-validation compares two models more accurately than it estimates the error of either \citep{yang2007,wager2020}. Applied to a noise estimate from the same sample, it gives a necessary and sufficient condition for the estimated error to be consistent that needs no moment beyond the second. We also show why the noise variance should be estimated separately rather than jointly with the scale, and we give a diagnostic for a misspecified shape. The fourth contribution is empirical. We compare eight covariance shapes, two ensemble baselines and the confidence intervals of \citet{fang2025} on seven synthetic designs, four plasmode designs \citep{franklin2014} built on public data sets and the same data sets with their real responses. Among the shapes is a variant of the adversarial random forest of \citet{watson2023} with CatBoost as the classifier, whose oblivious trees never see the response.

The experiments support a limited conclusion, which we state for our designs and settings. Kernels from adversarial random forests do not locate the errors of boosting. Covariances built from the trees of the fitted CatBoost model do best for a single fitted model among the shapes that need no refitting, and they cost little more than the fit itself. Ensembles describe the average shape of the error well. Ten members are too few to describe it for one data set, and fifty members are about as good as the fitted-tree covariances, better in some designs and worse in others. Every shape misses a large systematic part of the error. The intervals of \citet{fang2025}, which come with their own boosting algorithm, have the same problem in a stronger form: that algorithm is less accurate than CatBoost in most of our designs, its error is mostly bias, and its intervals, which leave bias out, cover $f$ far less often than nominal. The noise estimate is reliable only when the trees grown without the response can represent the regression function, and when it fails, coverage of $f$ fails with it. For intervals on a new response, conformal calibration gives the nominal coverage with any shape. A model of the noise variance, which our construction does not include, improves those intervals more than any error covariance does.

Section~\ref{sec:related} reviews related work. Section~\ref{sec:model} defines the error model. Section~\ref{sec:shapes} develops covariance shapes from trees, including the forward-reverse representation and its connection to CatBoost. Section~\ref{sec:scale} gives the theory for the scale. Section~\ref{sec:conformal} treats intervals for the response. Sections~\ref{sec:num} and~\ref{sec:real} report the experiments, and Section~\ref{sec:disc} discusses limitations and open problems. Proofs are in Appendix~\ref{app:proofs}.

\section{Related work}\label{sec:related}
\paragraph{Uncertainty for boosted trees.}
NGBoost \citep{duan2020} and probabilistic gradient boosting machines \citep{sprangers2021} fit a parametric distribution for $Y$ given $X$. \citet{brophy2022} estimate the predictive distribution of a boosted model from training points that are close under a tree kernel and recalibrate it on validation data. These methods target the response. \citet{malinin2021} separate knowledge uncertainty from data uncertainty with ensembles of CatBoost models, including virtual ensembles obtained by truncating a single model trained with stochastic gradient Langevin boosting \citep{ustimenko2021}. Ensemble variance measures the sampling variability of the fitted model. It is the most widely used quantity of this kind for boosting, and we use both bootstrap and virtual ensembles as baselines. For random forests \citep{breiman2001}, \citet{wager2014} estimate the sampling variance by the jackknife, and \citet{meinshausen2006} estimates conditional quantiles.

\paragraph{Inference for the regression function.}
Bayesian additive regression trees \citep{chipman2010} place a prior on sums of trees and give a posterior for $f$ by Markov chain Monte Carlo. It is a different model from boosting, not an error model for a boosted fit. \citet{zhou2022} show that a regularized form of stochastic boosting with trees whose structure does not depend on the response, which they call Boulevard, converges to a kernel ridge regression and is asymptotically normal. \citet{fang2025} build on this to give confidence intervals for $f$ and prediction intervals. These results require modified, non-adaptive boosting and give frequentist limits. Ours is a finite-sample Bayesian identity for boosting with fixed trees, and our error model is meant for an ordinary fitted model. We compare with the intervals of \citet{fang2025} in Section~\ref{sec:fth}.

\paragraph{Kernels, Gaussian processes and trees.}
\citet{lin2006} relate forests to adaptive nearest neighbours, and \citet{scornet2016} studied the link between forests and kernel estimates. \citet{davies2014} introduced kernels from random partitions, including the random forest kernel, and already used them as Gaussian process covariances, evaluated by test log-likelihood. Mondrian forests \citep{lakshminarayanan2016} put a Gaussian prior on leaf values over partitions drawn without the response, aiming at calibrated uncertainty, and \citet{petrillo2024} derives the Gaussian process limit of the prior of Bayesian additive regression trees and uses its kernel for regression. Tree kernels as Gaussian process covariances, including kernels from partitions that do not see the response, are therefore not new. Our variant takes the partitions from an adversarial random forest \citep{watson2023} and from its CatBoost analogue. \citet{sigrist2022} combines a boosted mean with a Gaussian process and estimates the two jointly, with the Gaussian process modelling structured variation in the data. In our construction the Gaussian process describes the error of a mean that has already been fitted, and its parts are estimated separately. \citet{ustimenko2023} show that boosting with randomized oblivious trees, whose splits are chosen with added random noise, and with shrinkage of the whole model at every step, converges as the number of iterations grows to kernel ridge regression with a kernel averaged over random tree structures, that is, to a Gaussian process posterior mean. They draw approximate posterior samples by perturbing the targets and running boosting again for each sample, and they evaluate the resulting knowledge uncertainty by error detection and out-of-domain detection. Theorem~\ref{thm:frb} is different in kind: it is an exact identity after finitely many steps for a given set of trees, it gives the prior explicitly, and its covariance is computed in closed form for the trees of a fitted model. It holds the splits fixed and requires a reverse pass.

\paragraph{Smoothers, backfitting and Gauss--Seidel.}
Backfitting is a block Gauss--Seidel iteration \citep{buja1989}. A symmetric smoother $S$ with eigenvalues in $[0,1)$ is the posterior mean under a Gaussian prior with covariance proportional to $S(I-S)\inv$, and backfitting with such smoothers converges to the posterior mean of an additive model, of which Bayesian backfitting is the Gibbs sampler \citep{hastie2000,gilboa2013}. Gauss--Seidel iterations are the deterministic counterparts of Gibbs scans, and the symmetric (forward-backward) scan corresponds to symmetric successive over-relaxation \citep{roberts1997,fox2017}; see \citet[Chapter~4]{saad2003} for the deterministic iterations. L2 boosting that applies a single linear learner $k$ times has smoother $I-(I-S)^{k}$ \citep{buhlmann2003}, and the case $k=2$ is Tukey's twicing. Theorem~\ref{thm:frb} combines these facts for boosting through several fixed trees.

\paragraph{Coverage of the regression function and of the response.}
Bayesian intervals for smoothing splines have close to nominal coverage of $f$ on average over the design points rather than at each point \citep{wahba1983,nychka1988}. Proposition~\ref{prop:cover} gives a related statement for a fitted error model and shows that no pointwise guarantee is possible without a correct shape. Split conformal prediction \citep{papadopoulos2002,vovk2005,lei2018} gives finite-sample coverage of a new response for any score. Locally weighted scores, which divide residuals by an estimate of their spread, and conformalized quantile regression \citep{romano2019} adapt the width to the input. The jackknife+ and CV+ \citep{barber2021} avoid a separate calibration set.

\section{The error model}\label{sec:model}
\subsection{Setting}
We observe independent and identically distributed pairs $(X_i,Y_i)$, $i=1,\dots,n$, with
\begin{equation}\label{eq:model}
Y_i=f(X_i)+\varepsilon_i,\qquad \E[\varepsilon_i\mid X_i]=0,\qquad \sigma^2:=\E[\varepsilon_i^2].
\end{equation}
We write $X=(X_1,\dots,X_n)$, $y=(Y_1,\dots,Y_n)\T$ and, when the meaning is clear, $f$ for the vector $(f(X_i))_i$. Let $m$ be a boosted model fitted to all $n$ observations. Our object is the error process $x\mapsto f(x)-m(x)$, given the training data, and in particular its covariance at a finite set of new inputs.

\subsection{Construction}
Split the data into $J$ folds of equal size. For $i$ in fold $j$ let $m_{-j}$ be the boosted model fitted without fold $j$, and define the held-out residual, the held-out error and the held-out shape value
\[
r_i=Y_i-m_{-j}(X_i),\qquad e_i=f(X_i)-m_{-j}(X_i),\qquad c_i=C_{-j}(X_i,X_i).
\]
Here $C$ is a covariance shape, a positive semidefinite function on pairs of inputs that may depend on the training data, and $C_{-j}$ is the same shape computed without fold $j$. Given a noise estimate $\hat\sigma^2$, the error model is
\begin{equation}\label{eq:main}
\begin{gathered}
\tilde f\sim\GP(m,V),\qquad V(x,x')=\hat\theta\,C(x,x'),\qquad \hat\theta=\frac{\hat R}{\ovl c},\\
\hat R=(\Rraw)_+,\qquad \Rraw=\frac1n\sum_{i=1}^nr_i^2-\hat\sigma^2,\qquad \ovl c=\frac1n\sum_{i=1}^nc_i .
\end{gathered}
\end{equation}
This is a valid Gaussian process for any positive semidefinite $C$. It is a model for the error of $m$ and is not derived as the posterior of a joint model for $(m,y)$. The level of $C$ cancels in $V$, so only its shape matters. The three parts can be estimated, and checked, separately. The mean is whatever boosted model is in use. The scale $\hat\theta$ requires only held-out residuals and a noise estimate, and Section~\ref{sec:scale} gives conditions under which it is consistent. The shape is a modelling choice, and Section~\ref{sec:shapes} describes the candidates we study.

Algorithm~\ref{alg:main} summarizes the procedure. Step~5 is needed only for intervals on a new response, which Section~\ref{sec:conformal} treats.

\begin{algorithm}[tbp]
\caption{Boosted mean with a separately estimated error covariance}\label{alg:main}
\begin{enumerate}[label=\arabic*.,leftmargin=2em,itemsep=1pt]
\item Grow trees on $X$ without the response, with an adversarial random forest or adversarial CatBoost (Section~\ref{sec:acb}). Center $y$, choose the tuning parameter by marginal likelihood and compute $\hat\sigma^2$ from \eqref{eq:sig}.
\item Fit the boosted model $m$ to all the data. With CatBoost, optionally add the reverse pass of Section~\ref{sec:cbexact}.
\item Choose a shape $C$. For each fold $j$, refit the boosted model without the fold to obtain $r_i$, and compute $c_i$.
\item Compute $\hat\theta$ and $V$ from \eqref{eq:main}. The error model is $\tilde f\sim\GP(m,V)$.
\item For intervals on $Y$, calibrate $w(x)=\{V(x,x)+\hat\sigma^2\}^{1/2}$, or a width from a model of the noise, on a separate calibration set (Lemma~\ref{lem:conf}).
\end{enumerate}
\end{algorithm}

\section{Covariance shapes from trees}\label{sec:shapes}
\subsection{The leaf kernel}
A forest has $T$ trees and $\ell_t(x)$ is the leaf of tree $t$ that contains $x$. Let $n_{t\ell}$ be the number of training points in leaf $\ell$ of tree $t$. The feature map $\phi(x)\in\R^p$ has one entry per leaf, $\phi_{t\ell}(x)=T^{-1/2}\ind\{\ell_t(x)=\ell\}$, and $\Phi$ has rows $\phi(X_i)\T$. The \emph{leaf kernel} is
\[
K(x,x')=\phi(x)\T\phi(x')=\frac1T\sum_{t=1}^T\ind\{\ell_t(x)=\ell_t(x')\}.
\]
We write $K=\Phi\Phi\T$ for the kernel matrix and $k(x)=\Phi\phi(x)$. The kernel is positive semidefinite, $K(x,x)=1$, and if $\beta\sim\N(0,\tau^2I_p)$ then $\phi(x)\T\beta$ is a Gaussian process with covariance $\tau^2K$.

\subsection{Splits that do not see the response}
The splits are \emph{response-free} if they are a function of $(X,U)$, where $U$ is a random seed that is independent of $y$ given $X$. The following statement is standard Bayesian linear regression \citep[Chapter~2]{rasmussen2006}. We state it to fix notation and to make clear what response-free splits provide.

\begin{proposition}[Exact posterior]\label{prop:post}
Let the splits be response-free. Given $(X,U)$, let $\beta\sim\N(0,\tau^2I_p)$ and $y=\Phi\beta+\varepsilon$ with $\varepsilon\sim\N(0,\sigma^2I_n)$ independent of $\beta$, and put $\lambda=\sigma^2/\tau^2$. Given $(X,U,y)$, the function $\phi\T\beta$ is a Gaussian process with mean $\hat f_\lambda(x)=k(x)\T(K+\lambda I)\inv y$ and covariance $\tau^2C_\lambda(x,x')$, where
\begin{equation}\label{eq:cov}
C_\lambda(x,x')=K(x,x')-k(x)\T(K+\lambda I)\inv k(x').
\end{equation}
Equivalently, the mean is $\phi(x)\T(\Phi\T\Phi+\lambda I)\inv\Phi\T y$ and the covariance is $\sigma^2\phi(x)\T(\Phi\T\Phi+\lambda I)\inv\phi(x')$.
\end{proposition}

An adversarial random forest grows its trees to separate the rows of $X$ from synthetic rows generated from $X$, so its splits are response-free. All $n$ observations can then be used both to build the kernel and to condition on $y$. The same holds for the adversarial CatBoost of Section~\ref{sec:acb}. If a tuning parameter such as the minimum leaf size is chosen with $y$, the statement holds for each fixed value only. Splits that are chosen with $y$ understate the noise even when there is no signal, as the next result shows.

\begin{proposition}[Selection bias]\label{prop:select}
Let $f$ be constant and $\varepsilon\sim\N(0,\sigma^2I_n)$. Take fixed partitions $P_1,\dots,P_k$, each with $q<n$ nonempty leaves. Let $\Pi_j$ be the orthogonal projection onto vectors that are constant on the leaves of $P_j$, and let $\hat\sigma_j^2=\|(I-\Pi_j)y\|^2/(n-q)$. If $\Pi_1\ne\Pi_2$, then $\E[\hat\sigma^2_j]=\sigma^2$ for each $j$ but $\E[\min_j\hat\sigma_j^2]<\sigma^2$.
\end{proposition}

\subsection{Leaf counts as a mean-field posterior}
A simple heuristic assigns each leaf a variance inversely proportional to its count. The next result identifies this heuristic as a mean-field approximation to the exact posterior of Proposition~\ref{prop:post}. It is a direct application of the standard result that the best factorized Gaussian approximation to a Gaussian keeps its mean and takes the inverse diagonal of its precision as variances \citep[Section~10.1.2]{bishop2006}; see also \citet{margossian2023}.

\begin{proposition}[Mean-field posterior]\label{prop:mf}
In the setting of Proposition~\ref{prop:post}, let $q$ minimize $\KL(q\,\|\,p(\beta\mid y))$ over Gaussian laws with independent coordinates. Then $q$ has the exact posterior mean, and under $q$ the function $\phi\T\beta$ has covariance
\begin{equation}\label{eq:mf}
\sigma^2\sum_{t=1}^T\frac{\ind\{\ell_t(x)=\ell_t(x')\}}{n_{t\ell_t(x)}+T\lambda}.
\end{equation}
This equals the exact posterior covariance when $T=1$.
\end{proposition}
The approximation drops the off-diagonal entries of $\Phi\T\Phi$, which count points shared by leaves of different trees. Every term in \eqref{eq:mf} is nonnegative, so the approximation cannot represent the negative dependence that the exact posterior has, and it overstates the covariance between inputs that share leaves.

\subsection{Forward-reverse boosting}\label{sec:frb}
Consider squared-error boosting from zero with $T$ given trees, learning rate $\eta\in(0,1)$ and leaf penalty $\gamma>0$, with one step per tree and fixed splits. Section~\ref{sec:catboost} shows that this is what CatBoost computes once its splits are chosen. Let $z(x)\in\{0,1\}^p$ collect the leaf indicators of all trees, let $Z$ have rows $z(X_i)\T$ and let $G=Z\T Z$. Let $D=\diag(n_{t\ell})$ be the diagonal of $G$, and $L$ the part of $G$ in blocks $(t,s)$ with $s<t$, so that $G=L+L\T+D$. Put $W=\eta(D+\gamma I)\inv$. \emph{Forward-reverse boosting} visits trees $1,\dots,T$ and then $T,\dots,1$. Each visit adds to the leaf values of the tree $\eta$ times the penalized leaf means of the current residuals, that is, $\eta$ times the sum of the residuals in the leaf divided by $n_{t\ell}+\gamma$.

\begin{theorem}[Exact Gaussian representation]\label{thm:frb}
Let the splits be fixed, and define
\begin{equation}\label{eq:M}
M=(W\inv+L)^{-\top}\,(2W\inv-D)\,(W\inv+L)\inv .
\end{equation}
\begin{enumerate}[label=(\alph*)]
\item The forward-reverse prediction at any $x$ is $z(x)\T MZ\T y$. The matrix $M$ is symmetric and positive definite, and $\Lambda:=M\inv-G$ is positive definite.
\item Suppose the leaf values have prior $w\sim\N(0,\sigma^2\Lambda\inv)$, and $y=Zw+\varepsilon$ with $\varepsilon\sim\N(0,\sigma^2I)$ independent of $w$. Given $y$, the function $z(\cdot)\T w$ is a Gaussian process whose mean is the forward-reverse prediction at every $x$ and whose covariance is $\sigma^2z(x)\T Mz(x')$.
\item Let $S_b$ be the smoother matrix of ordinary, forward-only boosting at the training points. The smoother matrix of forward-reverse boosting is
\[
\bar S=ZMZ\T=S_b+S_b\T-S_b\T S_b .
\]
Its eigenvalues lie in $[0,1)$. At the training points the prior covariance is $\sigma^2\bar S(I-\bar S)\inv$ and the posterior covariance is $\sigma^2\bar S$.
\end{enumerate}
\end{theorem}

The prior in (b) depends on the training inputs and on the splits, through $D$, $L$, $\eta$ and $\gamma$. It is a prior conditional on the design, as in kernel ridge regression with a data-dependent kernel.

\begin{remark}[Relation to known results]\label{rem:known}
With $Q=W\inv+L$, the matrix $M\inv=Q(2W\inv-D)\inv Q\T$ is the block symmetric successive over-relaxation (SSOR) splitting matrix of $G$ with diagonal part $W\inv$, and $\Lambda=M\inv-G$ is the remainder of that splitting \citep[Chapter~4]{saad2003}. One forward-reverse pass from zero is therefore one SSOR sweep on $Gw=Z\T y$, and Theorem~\ref{thm:frb}(a)--(b) says that this sweep is the posterior mean under the Gaussian prior whose precision is the remainder; the condition $2W\inv-D\succ0$ is the block form of the usual condition on the relaxation parameter. This is the deterministic counterpart of the correspondence between the forward-backward Gibbs scan and SSOR \citep{roberts1997,fox2017}. Part (c) is the identity of \citet{hastie2000} between a symmetric smoother and a Gaussian prior, applied to $\bar S$. When $S_b$ is symmetric, $\bar S=2S_b-S_b^2$, which is twicing \citep{buhlmann2003}, and in general $\tr(\bar S)=\tr(2S_b-S_b\T S_b)$ is one of the definitions of degrees of freedom in \citet[Section~2.7]{buja1989}. What Theorem~\ref{thm:frb} adds is the explicit prior on the leaf values of a boosted model and the identity at inputs outside the training set, which is what gives a covariance at new inputs.
\end{remark}

The posterior covariance has a simple frequentist reading.

\begin{corollary}[Sampling and bias parts]\label{cor:decomp}
Let $\bar s(x)=ZMz(x)$, so that the forward-reverse prediction at $x$ is $\bar s(x)\T y$. In the setting of Theorem~\ref{thm:frb}(b),
\[
\sigma^2z(x)\T Mz(x')=\sigma^2\bar s(x)\T\bar s(x')+\sigma^2z(x)\T M\Lambda Mz(x').
\]
For fixed $w$, the first term is the covariance of the forward-reverse predictions at $x$ and $x'$ over the noise. The second term is $\E_w[b(x)b(x')]$, where $b(x)=\E[\bar s(x)\T y\mid w]-z(x)\T w=-z(x)\T M\Lambda w$ is the bias of the prediction and the expectation is over the prior.
\end{corollary}

This split of a posterior variance into sampling variance and prior-averaged squared bias is standard for linear smoothers; it underlies the analysis of Bayesian intervals for smoothing splines by \citet{nychka1988}. Corollary~\ref{cor:decomp} explains the difference between the forward-reverse covariance and the \emph{smoother covariance} $s(x)\T s(x')$ introduced in Section~\ref{sec:cbexact}. The smoother covariance is the sampling part alone. The forward-reverse covariance adds an allowance for bias, which is largest where the leaves hold few points.

\begin{remark}[Scope]\label{rem:frb}
If the splits are chosen with $y$, as in ordinary boosting, Theorem~\ref{thm:frb}(a) still holds as an identity for the predictions, but the Gaussian model of (b) is no longer a model for the data that chose the splits. Splits grown on a separate sample, or grown without $y$ as in Section~\ref{sec:acb}, remove this problem. Ordinary forward-only boosting is not, in general, a posterior mean of this kind. Its smoother $S_b$ is not symmetric in general, and for $T=2$ it is symmetric only if the two one-tree smoothers commute. A posterior mean under a zero-mean Gaussian prior on $f$ with independent homoscedastic Gaussian noise always has a symmetric smoother, so $S_by$ is not such a posterior mean. This is the observation of \citet[Section~2.6]{buja1989} that only symmetric smoothers arise from penalized least squares, applied to boosting. It excludes one class of models, not every Bayesian model.
\end{remark}

The covariance in Theorem~\ref{thm:frb}(b) can be computed one column at a time by running the same sweeps with $Z\T y$ replaced by $z(x')$, so $M$ is never formed. Each column costs two sweeps through the trees, that is, $O(T(n+2^d))$ operations for trees of depth $d$.

\subsection{CatBoost}\label{sec:catboost}
\subsubsection{What CatBoost computes once its splits are chosen}\label{sec:cbexact}
CatBoost grows oblivious trees, in which all nodes at a given depth use the same split, so a tree of depth $d$ has $2^d$ leaves. With squared-error loss and its default settings on a CPU (plain boosting, minimal variance sampling \citep{ibragimov2019}, one Newton step per leaf, \texttt{boost\_from\_average}), CatBoost starts from the mean of the responses. On a GPU with small data sets the default is ordered boosting, to which the statement below does not apply. Each new tree then changes the prediction in leaf $\ell$ by $\eta$ times the sum of the current residuals in the leaf divided by $n_{t\ell}+\gamma$, where $\gamma$ is the parameter \texttt{l2\_leaf\_reg} (default 3). For squared error one Newton step coincides with this gradient step. Subsampling and the random perturbation of split scores enter the choice of the splits. We did not find documentation of whether leaf values use all observations under minimal variance sampling; our numerical check shows that in our runs they did. For given splits the fitted model is therefore the forward pass of Section~\ref{sec:frb} applied to the centered responses, and its predictions are linear in $y$.

This is a property of the software and not a theorem, so we checked it numerically with CatBoost 1.2.10 (Appendix~\ref{app:checks}). The forward pass, run on the trees of a fitted model, reproduces its predictions at new points to within $3\times10^{-7}$, which is the precision of CatBoost's single-precision leaf values. Two consequences follow.

First, the reverse pass needs only new leaf values. We compute them from the residuals of the fitted model and write them into the model. The result is a CatBoost model whose predictions are the posterior mean of Theorem~\ref{thm:frb} for its own trees. We call it \emph{forward-reverse CatBoost}. Its predictions agree with $\bar y+z(x)\T MZ\T(y-\bar y\ind)$, with $M$ formed explicitly, to within $2\times10^{-7}$.

Second, let $s(x)\in\R^n$ be the vector of smoother weights of the fitted CatBoost model at $x$, so that $m(x)=s(x)\T y$. If the splits were fixed and the noise had constant variance $\sigma^2$, the covariance of the predictions would be $\sigma^2s(x)\T s(x')$. We call $s(x)\T s(x')$ the \emph{smoother covariance}. It ignores the randomness of the splits and the bias of the fit.

\subsubsection{Adversarial CatBoost}\label{sec:acb}
An adversarial random forest \citep{watson2023} alternates two steps. A classifier learns to separate the data from synthetic data, and new synthetic data are then drawn from the fitted classifier. In the first round each column of $X$ is permuted separately. In later rounds a tree and a training point are drawn at random, and every input is drawn independently from the training points in the leaf of that point. The loop stops when the classifier is no better than chance, after a fixed number of rounds, or when the accuracy rises, and it keeps the classifier from the previous round.

We run the same loop with a CatBoost classifier of $T=100$ trees in place of the random forest. This is a modest variant of the method of \citet{watson2023}. CatBoost has no out-of-bag error, so we measure accuracy by two-fold cross-validation. The other choices follow the arfpy implementation of \citet{watson2023}. The result is a set of oblivious trees whose splits depend on $(X,U)$ only, which we use in two ways. First, the trees define a leaf kernel, to which Proposition~\ref{prop:post} applies as it does to the adversarial random forest. Second, Theorem~\ref{thm:frb} applied to these trees gives a Gaussian model for the data, because the splits were not chosen with $y$. By Theorem~\ref{thm:frb}(c), $\Var(y)=\sigma^2(I-\bar S)\inv$, so
\[
-2\log p(y)=n\log\sigma^2-\log\det(I-\bar S)+\frac{y\T(I-\bar S)y}{\sigma^2}+\text{const}.
\]
For a given $\eta$ this is minimized at $\hat\sigma^2=y\T(I-\bar S)y/n$. This is the noise estimate \eqref{eq:sig} below with $A=I-\bar S$, which is symmetric, depends on $(X,U)$ only and has eigenvalues in $(0,1]$, so Theorem~\ref{thm:cancel} covers it. We choose the depth from $\{4,6\}$ and $\eta$ from $\{0.03,0.1,0.3\}$ by marginal likelihood and keep $\gamma=3$.

\section{Theory for the scale}\label{sec:scale}
\subsection{The noise estimate}\label{sec:noise}
The results of this subsection are standard and are stated for later use. The posterior mean of Proposition~\ref{prop:post} is kernel ridge regression with penalty $\lambda$. Let $A=\lambda(K+\lambda I)\inv$ and $S=I-A$, so that $Sy$ is the vector of fitted values. The noise estimate is
\begin{equation}\label{eq:sig}
\hat\sigma^2=\frac{y\T Ay}{n}.
\end{equation}
In practice $y$ is centered first, which replaces $A$ by $HAH$ with $H=I-\ind\ind\T/n$. The results below use only that $A$ is symmetric, is a function of $(X,U)$ and has eigenvalues in $[0,1]$. Both versions satisfy this, and so does $I-\bar S$ from Section~\ref{sec:acb}.

\begin{proposition}[Two views of the noise estimate]\label{prop:noise}
Let $\lambda$ be fixed.
\begin{enumerate}[label=(\alph*)]
\item Under the Gaussian model of Proposition~\ref{prop:post} with the true $\lambda$ and no centering, $\E\hat\sigma^2=\sigma^2$, and $\hat\sigma^2$ maximizes the marginal likelihood for the given $\lambda$. Exact unbiasedness does not carry over to centered responses.
\item For a fixed regression function and noise that is homoscedastic given $(X,U)$,
\begin{equation}\label{eq:bias}
\E[\hat\sigma^2\mid X,U]-\sigma^2=\frac{f\T Af-\sigma^2\tr(S)}{n}.
\end{equation}
\end{enumerate}
\end{proposition}

Part (a) is the profile likelihood estimate of the noise variance, as in the generalized maximum likelihood criterion for smoothing splines \citep{wahba1985}, and part (b) is the expectation of a quadratic form. Identity \eqref{eq:bias} shows how the noise estimate can fail. Signal that the forest cannot represent, measured by $f\T Af$, is counted as noise. Flexibility, measured by the effective degrees of freedom $\tr(S)$, absorbs noise. The estimate is unbiased only when the two balance. Under the Gaussian model they balance on average, because $\E[f\T Af]=\tau^2\tr(AK)=\sigma^2\tr(S)$, but nothing guarantees the balance for a given function.

\subsection{Shared-noise cancellation}
Let $\bar R_n=\E[e_1^2]$ be the mean squared error of a fold model at a new point. Since $m_{-j}$ does not use observation $i$, $\E[\frac1n\sum_ir_i^2]=\sigma^2+\bar R_n$. A direct argument would bound the errors of $\frac1n\sum r_i^2$ and of $\hat\sigma^2$ separately. Each contains the fluctuation of $\frac1n\sum\varepsilon_i^2$, which is of order $n^{-1/2}$ and requires a fourth moment to control. The two terms use the same noise, however, and this part cancels.

\begin{theorem}[Shared-noise cancellation]\label{thm:cancel}
Let $\hat\sigma^2=y\T Ay/n$, where $A$ is symmetric, is a function of $(X,U)$ and has eigenvalues in $[0,1]$, and let $S=I-A$.
\begin{enumerate}[label=(\alph*)]
\item For every sample,
\begin{equation}\label{eq:identity}
\Rraw=\frac1n\sum_ie_i^2+\frac2n\sum_ie_i\varepsilon_i+\frac{\varepsilon\T S\varepsilon-f\T Af}{n}-\frac{2f\T A\varepsilon}{n}.
\end{equation}
\item Let $J$ be fixed, $\E[\varepsilon_i^2\mid X_i]\le\bar\sigma^2$, $n\bar R_n\to\infty$, $\frac1n\sum_ie_i^2/\bar R_n\to1$ in probability and $f\T A^2f=o_p((n\bar R_n)^2)$. Then
\[
\frac{\Rraw}{\bar R_n}=1+\frac{\varepsilon\T S\varepsilon-f\T Af}{n\bar R_n}+o_p(1),
\]
so $\hat R/\bar R_n\to1$ in probability if and only if $\varepsilon\T S\varepsilon-f\T Af=o_p(n\bar R_n)$.
\item Let $J$ be fixed, $n\bar R_n\to\infty$ and $\frac1n\sum_ie_i^2/\bar R_n\to1$ in probability. Suppose that the $\varepsilon_i$ are independent of $(X,U)$ and that
\[
\tr(S)=O_p(n\bar R_n),\qquad \frac{\max_iS_{ii}}{\tr(S)}\to0\ \text{in probability},\qquad f\T Af-\sigma^2\tr(S)=o_p(n\bar R_n).
\]
Then $\hat R/\bar R_n\to1$ in probability. No moment of $\varepsilon$ beyond the second is needed.
\end{enumerate}
\end{theorem}

The cancellation in Theorem~\ref{thm:cancel} is the mechanism by which the leading noise term of cross-validation, which does not depend on the model, cancels when two models are compared \citep{yang2007,wager2020}. Here it cancels between the cross-validated error and a noise estimate computed on the same sample. Theorem~\ref{thm:cancel} replaces the requirement $\sqrt n\,\bar R_n\to\infty$ of a direct argument by $n\bar R_n\to\infty$. If $\bar R_n$ decays like $n^{-a}$, a direct argument therefore covers only $a<1/2$, while the theorem covers $a<1$. The price is the balance condition in (c), which by \eqref{eq:bias} says that the bias of $\hat\sigma^2$ is small compared with the error we want to measure. The condition $\frac1n\sum_ie_i^2/\bar R_n\to1$ is a stability assumption on the fold models. It holds, for example, when the held-out errors within a fold are weakly dependent given the data outside the fold, but it is not automatic.

A simpler sufficient condition would make each half of the balance small by itself. The next result shows why that condition is of little use.

\begin{proposition}[Making both terms negligible defeats the purpose]\label{prop:defeat}
Let $J$ be fixed, $\E[\varepsilon_i^2\mid X_i]\le\bar\sigma^2$, $n\bar R_n\to\infty$ and $\frac1n\sum_ie_i^2/\bar R_n\to1$ in probability. If $\tr(S)=o_p(n\bar R_n)$ and $f\T Af=o_p(n\bar R_n)$, then $\hat R/\bar R_n\to1$ in probability. In that case, however, the forest ridge fit itself satisfies $\frac1n\E[\|Sy-f\|^2\mid X,U]=o_p(\bar R_n)$.
\end{proposition}
Under these conditions the forest ridge fit would have an in-sample error of smaller order than the error of the boosted model, and there would be little reason to use boosting for the mean. Condition (c) allows the forest fit to be of the same order as the boosted model or a constant factor worse, which is the case of interest. In our synthetic designs $\tr(S)$ is about as large as $n\bar R_n$ or larger, and in the plasmode designs it is between a quarter and three quarters of $n\bar R_n$ (Table~\ref{tab:noise}).

\subsection{The fold models and the final model}
The held-out errors come from models fitted to $n'=(1-1/J)n$ observations, while $m$ uses all $n$. Let $R(k)$ and $v(k)$ denote the prediction error and the mean of $C(X,X)$ at a new point for a training set of size $k$, so that $\bar R_n=R(n')$. The estimated scale targets $R(n')/v(n')$, but the deployed process needs $R(n)/v(n)$.

\begin{proposition}[Fold-size distortion]\label{prop:fold}
Let $\rho_n=\{R(n')/v(n')\}/\{R(n)/v(n)\}$. If $\hat R/R(n')\to1$ and $\ovl c/v(n')\to1$ in probability, then $\hat\theta/\{R(n)/v(n)\}\to1$ in probability if and only if $\rho_n\to1$. If $R(k)=c_Rk^{-a}\{1+o(1)\}$ and $v(k)=c_vk^{-b}\{1+o(1)\}$, then $\rho_n\to(1-1/J)^{\,b-a}$.
\end{proposition}
That $J$-fold cross-validation estimates the error at training size $n'$ rather than $n$ is well known \citep{burman1989,arlot2010,bates2024}; the proposition only states what this means for the ratio of error to shape. The distortion vanishes only if the shape shrinks at the same rate as the error of the boosted model. If boosting learns faster than the forest, then $a>b$ and the scale is too large. A larger $J$ reduces the distortion.

\subsection{Why the noise variance is estimated first}
Suppose instead that $(\theta,\sigma^2)$ are fitted jointly to the held-out residuals through the working model $r_i\sim\N(0,\theta c_i+\sigma^2)$, independently across $i$.
\begin{proposition}[Weak identification]\label{prop:fisher}
Let $a_i=(\theta c_i+\sigma^2)^{-2}$, and let $\E_a$ and $\Var_a$ denote the mean and variance of $\{c_i\}$ with weights proportional to $a_i$. The Fisher information for $(\theta,\sigma^2)$ has determinant $\frac14(\sum_ia_i)^2\Var_a(c_i)$, which is zero if and only if all $c_i$ are equal. Not knowing $\sigma^2$ inflates the asymptotic variance of the estimate of $\theta$ by the factor $(1+\kappa^2)/\kappa^2$, where $\kappa^2=\Var_a(c_i)/\E_a[c_i]^2$.
\end{proposition}
This is a standard Fisher information calculation. Held-out shape values $c_i$ typically vary little relative to their mean, so $\kappa^2$ is small and the joint fit is poorly identified. In our experiments it often collapses the scale to nearly zero (Section~\ref{sec:resnoise}).

\subsection{Coverage of the regression function}
Let $e=f(X)-m(X)$ and $c=C(X,X)>0$ at a new input $X$, given the training data. The scale in \eqref{eq:main} aims at $\theta_0=\E[e^2]/\E[c]$.
\begin{proposition}[Coverage under a misspecified shape]\label{prop:cover}
Let $\cD=\E[c]\,\E[e^2/c]/\E[e^2]$. For every $z>0$,
\begin{equation}\label{eq:D}
\P\bigl(|e|\le z\sqrt{\theta_0c}\bigr)\ge1-\frac{\cD}{z^2}.
\end{equation}
If $\E[e^2\mid c]=\theta_0c$, then $\cD=1$. No positive lower bound on the coverage holds for all joint laws of $(e,c)$.
\end{proposition}
As an example, let $(c,e^2)$ be $(0.01,1)$ or $(0.50,0)$ with equal probability. Then $\theta_0=1.96$, $\cD=25.5$, and the nominal 90\% interval covers 50\% of new inputs. When the noise variance is constant, $\cD$ can be estimated by $\ovl c\cdot\frac1n\sum_i(r_i^2-\hat\sigma^2)/c_i\big/\hat R$. A large value indicates that the shape assigns too little variance to inputs with large errors. A value near one does not show that the shape is right, since a constant shape always has $\cD=1$.

\section{Intervals for the response}\label{sec:conformal}
For a new response, the error model suggests the width $w(x)=\{V(x,x)+\hat\sigma^2\}^{1/2}$, and split conformal calibration gives finite-sample coverage. The following is the standard guarantee for locally weighted split conformal prediction \citep{papadopoulos2002,vovk2005,lei2018}, stated for reference.

\begin{lemma}[Split conformal coverage]\label{lem:conf}
Let $m$ and $w>0$ be computed from a training set, and let $(X_i,Y_i)$, $i=1,\dots,N$, be a calibration set that, together with the test point $(X_{N+1},Y_{N+1})$, is exchangeable given the training set. Let $\nu_i=|Y_i-m(X_i)|/w(X_i)$, and let $\hat q$ be the $\lceil(N+1)(1-\alpha)\rceil$-th smallest of $\nu_1,\dots,\nu_N$, or $\infty$ if that index exceeds $N$. Then
\[
\P\bigl(|Y_{N+1}-m(X_{N+1})|\le\hat q\,w(X_{N+1})\bigr)\ge1-\alpha,
\]
and the probability is at most $1-\alpha+1/(N+1)$ if the scores have no ties almost surely.
\end{lemma}
The guarantee holds for any positive $w$, including a constant, so correct average coverage is not evidence that the covariance is right. Interval width, the interval score and coverage within groups of inputs are needed to judge a shape. The lemma also says nothing about $f$, since the scores depend on $e$ and $\varepsilon$ only through their sum. When the noise variance depends on $x$, a width that models it directly, such as a regression of $|r_i|$ on $X_i$ \citep{lei2018}, can be expected to do better than $w$, which assumes a constant noise variance. We include this residual-model width as a baseline.

\section{Simulation and plasmode study}\label{sec:num}
\subsection{Designs}
\paragraph{Synthetic designs.}
Each data set has $n=500$ training points, ten inputs on $[0,1]$ and noise variance one. The designs are the Friedman function \citep{friedman1991} with inputs that are correlated through one factor (latent correlation 0.7), with Gaussian, Student $t_3$ and heteroscedastic noise; the Friedman function with independent inputs; the Friedman function with independent relevant inputs and five correlated irrelevant inputs; a sine function $5\sin(5\pi x_1)$ with independent inputs; and a step function of five inputs with correlated inputs.

\paragraph{Plasmode designs.}
We take four public data sets: California housing \citep{pace1997} (20{,}640 records, 8 inputs), wine quality \citep{cortez2009} (both colours, 11 inputs), abalone \citep{nash1994} (8 inputs, with sex coded as two indicators) and kin8nm from the DELVE collection \citep{delve1996} (8 inputs). The last three were obtained from OpenML \citep{vanschoren2014}. We drop exact duplicate records, which removes 1{,}179 of the 6{,}497 wine records and none of the others, and standardize the response. A large CatBoost model (2000 trees of depth 6, learning rate 0.03) is fitted to all records. Its predictions serve as $f$, and the noise is drawn with replacement from its five-fold out-of-fold residuals. Both are divided by the residual standard deviation, so the noise variance is one and the noise is homoscedastic by construction. We fix 400 test records, and each data set draws 700 of the remaining records without replacement, 500 for training and 200 for calibration.

\subsection{Methods compared}
The mean is CatBoost 1.2.10 with 300 trees of depth 4, learning rate 0.1 and otherwise default settings, and we use $J=5$ folds. Table~\ref{tab:shapes} lists the covariance shapes. RP uses extremely randomized trees \citep{geurts2006} fitted to pure noise. The leaf-kernel shapes use 100 trees, and their tuning parameter (the minimum leaf size for forests, the depth for adversarial CatBoost) is chosen by marginal likelihood. The noise estimate comes from the adversarial random forest for the shapes Co, AF, LC, FR, SM, VE and BE, and from their own trees for RP, AC and AC-FR. The two ensemble baselines use ten members with the settings of the mean. For VE we train CatBoost with posterior sampling, which enables stochastic gradient Langevin boosting, and use its ten virtual ensemble members \citep{malinin2021}. For BE we refit CatBoost to ten bootstrap samples. In both cases the shape is the empirical covariance of the member predictions, and the held-out values $c_i$ are member variances computed within each fold. For intervals on the response we also use the residual model AR, a CatBoost regression of the absolute held-out residuals $|r_i|$ on $X_i$ whose predictions serve directly as $w(x)$. Unless stated otherwise the mean is ordinary CatBoost. Section~\ref{sec:frbmean} replaces it by forward-reverse CatBoost, and Section~\ref{sec:fth} compares the whole procedure with the method of \citet{fang2025}, which has its own mean.

\begin{table}[tbp]\centering\small\setlength{\tabcolsep}{3.5pt}
\caption{Covariance shapes compared. ``Response-free'' means that the trees behind the shape are grown without the response.}\label{tab:shapes}
\begin{tabular}{llll}\toprule
Label&Shape&Trees&Resp.-free\\ \midrule
Co&Constant variance, independent errors&none&yes\\
AF&Leaf-kernel posterior \eqref{eq:cov}&adversarial random forest&yes\\
RP&Leaf-kernel posterior \eqref{eq:cov}&extra trees fitted to pure noise&yes\\
LC&Leaf counts \eqref{eq:mf}&adversarial random forest&yes\\
AC&Leaf-kernel posterior \eqref{eq:cov}&adversarial CatBoost&yes\\
AC-FR&Forward-reverse covariance, Theorem~\ref{thm:frb}&adversarial CatBoost&yes\\
FR&Forward-reverse covariance, Theorem~\ref{thm:frb}&fitted CatBoost model&no\\
SM&Smoother covariance $s(x)\T s(x')$&fitted CatBoost model&no\\
VE&Covariance of virtual ensemble members&CatBoost with posterior sampling&no\\
BE&Covariance of bootstrap ensemble members&ten refitted CatBoost models&no\\
\bottomrule\end{tabular}
\end{table}

\subsection{Performance measures}\label{sec:measures}
Results are averages over 40 data sets per design, evaluated at 400 fixed test inputs. To measure the actual error covariance, we refit CatBoost and forward-reverse CatBoost to 600 further independent data sets per design and compute the second-moment matrix of $f-m$ at the test inputs. Two halves of the 600 refits give matrices with cosine similarity of at least 0.96. We use the following measures.
\begin{itemize}
\item \emph{Rank correlation per data set}: the Spearman correlation between the assumed variances $C(x,x)$ of one data set and the actual mean squared errors at the 400 test inputs, averaged over the 40 data sets. This is what a user with one data set obtains.
\item \emph{Rank correlation of the average shape}: the same correlation for the assumed covariance averaged over the 40 data sets. It removes the sampling noise of the shape and measures its systematic agreement with the error.
\item \emph{Top ten}: the share of the actual error energy in its ten leading eigendirections that is captured by the ten leading eigendirections of the average assumed covariance.
\item \emph{Bias share}: the share of the actual mean squared error that is due to the mean error over training samples, that is, the systematic part.
\item \emph{Coverage of $f$}: the fraction of test inputs at which $|f(x)-m(x)|\le1.645\{V(x,x)\}^{1/2}$, overall and within the thirds of test inputs with the smallest and largest assumed variance. \emph{Regional coverage} applies the same rule to averages of $f-m$ over 15 regions: the half-spaces at the median of each of the first five inputs, the four quadrants of inputs 1 and 4, and the whole test set.
\item \emph{Interval score}: for intervals on $Y$, the score of \citet{gneiting2007} at level 90\%, which adds the width and $2/\alpha$ times the distance by which a miss falls outside. Lower is better. We report the percent change relative to a constant width, with standard errors from the paired differences.
\end{itemize}

\subsection{The noise estimate}\label{sec:resnoise}
\begin{table}[tbp]\centering\scriptsize\setlength{\tabcolsep}{3pt}
\caption{Noise estimation. The true noise variance is one. RMSE is that of CatBoost for $f$. ``Balance'' is $\{f\T Af-\tr(S)\}/(nR_n)$, which Theorem~\ref{thm:cancel} requires to be near zero, and $R_n$ is the error of the final model. Coverage of $f$ is at nominal 90\%, using the shape that belongs to each noise estimate; AF$^*$ uses the true noise variance. ``Coll.''\ counts the data sets, out of 40, in which fitting $(\theta,\sigma^2)$ jointly with the AF shape gives a model error below 2\% of the truth.}\label{tab:noise}
\begin{tabular}{lccccccccccccc}\toprule
&&$\frac{\tr(S)}{nR_n}$&\multicolumn{3}{c}{$\hat\sigma^2$}&\multicolumn{3}{c}{Balance}&\multicolumn{4}{c}{Coverage of $f$ (\%)}&\\ \cmidrule(lr){4-6}\cmidrule(lr){7-9}\cmidrule(lr){10-13}
Design&RMSE&AF&AF&AC&AC-FR&AF&AC&AC-FR&AF$^*$&AF&AC&AC-FR&Coll.\\ \midrule
Friedman, correlated&0.79&0.97&1.02&1.05&1.76&$+0.04$&$+0.11$&$+1.26$&90&89&89&41&23\\
\quad with $t_3$ noise&0.78&0.99&1.02&1.00&1.80&$+0.03$&$+0.01$&$+1.35$&90&89&90&31&20\\
\quad with uneven noise&0.79&0.95&1.06&1.03&1.84&$+0.07$&$+0.07$&$+1.32$&91&89&90&32&28\\
Friedman, independent&0.85&1.06&0.84&1.17&1.90&$-0.23$&$+0.25$&$+1.24$&92&93&85&36&17\\
Friedman, irrelevant inputs&0.85&1.01&1.06&1.06&3.03&$+0.08$&$+0.08$&$+2.81$&91&89&79&4&17\\
Sine, independent&0.59&2.13&1.78&1.85&7.84&$+2.30$&$+2.50$&$+20.01$&90&21&28&0&20\\
Step, correlated&0.92&0.85&1.35&2.13&4.41&$+0.42$&$+1.35$&$+4.05$&92&67&51&0&0\\
\midrule
\multicolumn{14}{l}{\emph{Plasmode designs on real inputs}}\\
California housing&0.84&0.68&1.10&1.16&1.31&$+0.15$&$+0.24$&$+0.45$&91&90&87&75&18\\
Wine quality&0.63&0.72&0.97&1.05&1.13&$-0.08$&$+0.14$&$+0.33$&90&91&90&84&13\\
Abalone&0.61&0.52&1.13&1.09&1.17&$+0.33$&$+0.24$&$+0.45$&91&88&91&84&14\\
Kin8nm&1.49&0.24&1.57&0.99&1.48&$+0.27$&$0.00$&$+0.22$&90&84&91&85&11\\
\bottomrule\end{tabular}
\end{table}

When the noise estimate is close to one, the scale works. In the three correlated Friedman designs the AF and AC estimates average 1.00 to 1.06, the balance terms are small, and coverage of $f$ with the estimated noise variance is 89 or 90\%, as it is with the true one (Table~\ref{tab:noise}). With independent inputs AF understates the noise and AC overstates it, and AC is the more variable of the two. When the response-free trees cannot represent $f$, the method fails. In the sine design both estimates average about 1.8 and coverage of $f$ drops to 21\% (AF) and 28\% (AC). In the step design it drops to 67\% and 51\%.

Forward-reverse boosting on the adversarial CatBoost trees overstates the noise in every synthetic design, by a factor between 1.8 and 7.8. The marginal likelihood prefers a model whose 100 response-free trees fit $f$ poorly, so $f\T Af$ is large and coverage of $f$ collapses. That the Gaussian model is a correct model for the data in the sense of Remark~\ref{rem:frb} does not help when its prior puts little mass near $f$.

In the plasmode designs the estimates are closer to one, between 0.97 and 1.16 for AF and AC, except for AF on kin8nm, where the estimate averages 1.57 with a standard deviation of 0.62 across data sets. Coverage of $f$ with the estimated noise variance is between 84 and 91\%. Fitting the scale and the noise jointly collapses the scale in up to 28 of 40 data sets, in line with Proposition~\ref{prop:fisher}, and coverage of $f$ with the jointly fitted model is only 24 to 66\% outside the step design (Table~\ref{tab:estcov} in Appendix~\ref{app:more}). The proposition gives the loss of information but not the direction of the error or the frequency of collapse. Adversarial training helps the noise estimate: with random partitions (RP), coverage of $f$ with the estimated noise variance is between 45 and 77\% in the Friedman designs (Table~\ref{tab:estcov}).

\subsection{Agreement with the actual error covariance}
\begin{table}[tbp]\centering\scriptsize
\caption{Rank correlation per data set between the assumed variance and the actual mean squared error of CatBoost at 400 test inputs, averaged over 40 data sets. Standard errors are at most 0.03. VE and BE have ten members; the last column is a bootstrap ensemble with 50 members. The largest value among the first nine columns is in bold.}\label{tab:rank}
\begin{tabular}{lcccccccccc}\toprule
&\multicolumn{7}{c}{Leaf kernels and fitted trees}&\multicolumn{3}{c}{Ensembles}\\ \cmidrule(lr){2-8}\cmidrule(lr){9-11}
Design&AF&RP&LC&AC&AC-FR&FR&SM&VE&BE&BE$_{50}$\\ \midrule
Friedman, correlated&$+0.09$&$+0.14$&$+0.12$&$+0.29$&$+0.29$&$+0.41$&$\mathbf{+0.44}$&$+0.23$&$+0.32$&$+0.50$\\
\quad with $t_3$ noise&$+0.09$&$+0.16$&$+0.12$&$+0.30$&$+0.33$&$+0.44$&$\mathbf{+0.45}$&$+0.27$&$+0.34$&$+0.48$\\
\quad with uneven noise&$+0.10$&$+0.14$&$+0.13$&$+0.25$&$+0.25$&$+0.49$&$+0.45$&$+0.36$&$\mathbf{+0.53}$&$+0.69$\\
Friedman, independent&$+0.04$&$+0.09$&$+0.28$&$+0.38$&$+0.40$&$+0.49$&$\mathbf{+0.51}$&$+0.24$&$+0.22$&$+0.36$\\
Friedman, irrelevant inputs&$-0.07$&$-0.02$&$+0.35$&$+0.24$&$+0.31$&$+0.54$&$\mathbf{+0.57}$&$+0.25$&$+0.25$&$+0.40$\\
Sine, independent&$+0.07$&$+0.12$&$+0.33$&$+0.45$&$+0.48$&$+0.51$&$\mathbf{+0.54}$&$+0.19$&$+0.16$&$+0.23$\\
Step, correlated&$+0.52$&$+0.49$&$+0.53$&$+0.32$&$+0.25$&$+0.48$&$+0.55$&$+0.24$&$\mathbf{+0.69}$&$+0.84$\\
\midrule
\multicolumn{11}{l}{\emph{Plasmode designs on real inputs}}\\
California housing&$-0.05$&$+0.24$&$+0.22$&$+0.32$&$+0.39$&$\mathbf{+0.43}$&$\mathbf{+0.43}$&$+0.20$&$+0.38$&$+0.50$\\
Wine quality&$-0.05$&$+0.42$&$+0.30$&$+0.49$&$+0.58$&$\mathbf{+0.67}$&$+0.66$&$+0.21$&$+0.38$&$+0.53$\\
Abalone&$+0.16$&$+0.40$&$+0.19$&$+0.48$&$+0.51$&$\mathbf{+0.59}$&$+0.56$&$+0.18$&$+0.38$&$+0.46$\\
Kin8nm&$+0.02$&$+0.08$&$+0.23$&$+0.30$&$+0.32$&$\mathbf{+0.35}$&$\mathbf{+0.35}$&$+0.20$&$+0.28$&$+0.41$\\
\bottomrule\end{tabular}
\end{table}

\begin{table}[tbp]\centering\scriptsize
\caption{Agreement of the average assumed covariance (over 40 data sets) with the actual error covariance of CatBoost over 600 refits. Bootstrap standard errors of the rank correlations are at most 0.07. ``Top ten'' is in percent. ``Bias'' is the percent of actual mean squared error that is systematic.}\label{tab:geom}
\begin{tabular}{lcccccccccc}\toprule
&\multicolumn{5}{c}{Rank correlation, average shape}&\multicolumn{4}{c}{Top ten}&\\ \cmidrule(lr){2-6}\cmidrule(lr){7-10}
Design&AC&FR&SM&VE&BE&AC&FR&VE&BE&Bias\\ \midrule
Friedman, correlated&$+0.37$&$+0.45$&$+0.48$&$+0.62$&$\mathbf{+0.71}$&22&42&66&33&39\\
\quad with $t_3$ noise&$+0.41$&$+0.48$&$+0.50$&$\mathbf{+0.69}$&$\mathbf{+0.69}$&23&42&69&38&39\\
\quad with uneven noise&$+0.35$&$+0.53$&$+0.50$&$+0.78$&$\mathbf{+0.82}$&22&40&65&43&39\\
Friedman, independent&$+0.45$&$+0.54$&$+0.56$&$\mathbf{+0.72}$&$+0.55$&25&41&77&32&43\\
Friedman, irrelevant inputs&$+0.34$&$+0.59$&$+0.61$&$\mathbf{+0.74}$&$+0.60$&17&41&73&33&41\\
Sine, independent&$+0.54$&$+0.59$&$+0.61$&$\mathbf{+0.62}$&$+0.32$&23&43&63&42&28\\
Step, correlated&$+0.41$&$+0.54$&$+0.62$&$+0.70$&$\mathbf{+0.96}$&12&26&51&49&58\\
\midrule
\multicolumn{11}{l}{\emph{Plasmode designs on real inputs}}\\
California housing&$+0.39$&$+0.48$&$+0.46$&$+0.54$&$\mathbf{+0.67}$&13&21&41&19&57\\
Wine quality&$+0.58$&$\mathbf{+0.76}$&$+0.74$&$+0.58$&$+0.73$&15&19&19&18&50\\
Abalone&$+0.57$&$+0.75$&$+0.69$&$+0.50$&$\mathbf{+0.77}$&20&23&16&23&48\\
Kin8nm&$+0.36$&$+0.38$&$+0.39$&$\mathbf{+0.53}$&$\mathbf{+0.53}$&11&12&38&10&75\\
\bottomrule\end{tabular}
\end{table}

The adversarial random forest does not locate the errors of boosting. Per data set, the rank correlation between its variance and the actual error variance lies between $-0.07$ and 0.10 in the Friedman designs and between $-0.05$ and 0.16 in the plasmode designs (Table~\ref{tab:rank}). Random partitions do at least as well in every design except the step design, so adversarial training of a random forest adds nothing to the shape. Adversarial CatBoost does better, with values between 0.24 and 0.45 in the synthetic designs and between 0.30 and 0.49 in the plasmode designs, and forward-reverse boosting on its trees gives similar values.

The two covariances built from the trees of the fitted CatBoost model agree best with the error of a single fitted model. FR or SM has the largest per-data-set rank correlation, alone or tied, in nine of the eleven designs, with values between 0.41 and 0.57 in the synthetic designs and between 0.35 and 0.67 in the plasmode designs. The bootstrap ensemble is best in the remaining two, the design with uneven noise (0.53) and the step design (0.69). The virtual ensemble ranks between 0.18 and 0.36 throughout.

The ensembles improve quickly with more members. With 50 bootstrap members the rank correlation rises to between 0.23 and 0.84, and the ensemble matches or exceeds FR and SM in six of the eleven designs: the three correlated Friedman designs, the step design, California housing and kin8nm. FR and SM remain ahead with independent inputs, irrelevant inputs, the sine function, wine quality and abalone. A 50-member ensemble needs 50 extra fits for the model alone and 250 more for the held-out values $c_i$.

The ensembles look different again once their sampling noise is averaged away. For the average shape over 40 data sets, which corresponds to roughly 400 members, the bootstrap or virtual ensemble has the highest rank correlation in ten of the eleven designs, and the virtual ensemble captures 16 to 77\% of the leading-direction energy, against 12 to 43\% for FR (Table~\ref{tab:geom}). Ensembles therefore estimate the right quantity, but ten members estimate it too noisily for one data set. FR and SM are deterministic given the fitted trees, and they need no refitting.

Even the best shape is far from the truth. The ten leading directions hold 40 to 80\% of the actual error energy, while the assumed covariances spread their energy more evenly: their ten leading directions hold 6 to 15\% for AF, AC and FR, 19 to 27\% for BE, 28 to 37\% for SM and 38 to 54\% for VE (Table~\ref{tab:geom2} in Appendix~\ref{app:more}). A large part of the error is systematic: averaged over the test inputs, 28 to 58\% of the squared error in the synthetic designs and 48 to 75\% in the plasmode designs is bias that repeats from one training set to the next (Table~\ref{tab:geom}). Ensemble variance does not see this part at all. A posterior covariance built from leaf membership sees it only through the bias allowance of Corollary~\ref{cor:decomp}, which does not depend on $f$.

\subsection{Coverage of the function and of regional averages}
\begin{table}[tbp]\centering\scriptsize\setlength{\tabcolsep}{3pt}
\caption{Coverage in percent at nominal 90\%, with $\sigma^2$ known. Standard errors are at most 1 point for $f$ at a point and 4 points for regional averages.}\label{tab:cover}
\begin{tabular}{lcccccccccccccc}\toprule
&\multicolumn{5}{c}{$f$ at a point}&\multicolumn{9}{c}{Regional averages}\\ \cmidrule(lr){2-6}\cmidrule(lr){7-15}
Design&Co&AF&FR&VE&BE&Co&AF&LC&AC&AC-FR&FR&SM&VE&BE\\ \midrule
Friedman, correlated&94&90&90&81&89&71&84&100&86&89&87&100&76&92\\
\quad with $t_3$ noise&93&90&89&79&88&70&83&100&85&88&86&98&72&91\\
\quad with uneven noise&94&91&90&81&89&70&85&100&86&90&89&100&78&94\\
Friedman, independent&94&92&90&81&89&76&86&100&87&90&91&100&75&95\\
Friedman, irrelevant inputs&94&91&90&81&89&64&75&100&76&81&82&99&64&89\\
Sine, independent&92&90&87&78&85&70&83&99&83&93&88&100&71&90\\
Step, correlated&93&92&92&88&94&72&84&99&88&90&90&100&72&95\\
\midrule
\multicolumn{15}{l}{\emph{Plasmode designs on real inputs}}\\
California housing&92&91&88&79&88&79&93&100&93&94&93&100&80&96\\
Wine quality&91&90&88&81&88&66&90&99&94&93&85&99&73&93\\
Abalone&93&91&91&80&90&58&87&100&86&87&82&100&69&87\\
Kin8nm&91&90&87&78&87&76&92&100&88&92&92&100&80&98\\
\bottomrule\end{tabular}
\end{table}

Pointwise coverage of $f$ separates the shapes only weakly, and a constant variance does as well as any (Table~\ref{tab:cover}). The average hides uneven coverage. In the correlated Friedman design the AF intervals cover 82\% in the third of inputs with the smallest assumed variance and 94\% in the third with the largest, while AC covers 91 and 92\% and FR 88 and 92\%. The diagnostic $\cD$ of Proposition~\ref{prop:cover} agrees, with values of 1.24 for AF, 1.02 for AC and 1.05 for FR. The virtual ensemble is the extreme case. Its variance is too uneven: across designs it covers 57 to 80\% of the low-variance third and 94 to 97\% of the high-variance third, its diagnostic lies between 2.2 and 4.1, and its overall coverage is 78 to 88\%. The diagnostic thus flags the one shape whose pointwise intervals fail. The bootstrap ensemble errs in the same direction but less, with $\cD$ between 0.90 and 1.40 and coverage between 73 and 94\% in the low-variance third (Table~\ref{tab:diag} in Appendix~\ref{app:more}).

Regional averages separate the shapes more clearly. Independent errors cover only 58 to 79\% of them. Leaf counts and the smoother covariance cover 98 to 100\%, because both assume too much positive dependence between test inputs. The covariances AF, AC, AC-FR and FR cover between 75 and 94\%, and the bootstrap ensemble between 87 and 98\%. No shape is closest to the nominal level in every design.

\subsection{Conformal intervals for the response}
\begin{table}[tbp]\centering\scriptsize\setlength{\tabcolsep}{3pt}
\setlength{\tabcolsep}{2pt}\caption{Split conformal intervals at 90\% with 200 calibration points. Coverage is between 89 and 91\% for every method. The first column gives the interval score of a constant width, and the others the percent change in score relative to it, with paired standard errors. The lowest change in each row is in bold.}\label{tab:conf}
\begin{tabular}{lccccccccc}\toprule
&&\multicolumn{5}{c}{Error covariance plus constant noise}&\multicolumn{2}{c}{Ensembles}&Noise model\\ \cmidrule(lr){3-7}\cmidrule(lr){8-9}\cmidrule(lr){10-10}
Design&Co&AF&AC&AC-FR&FR&SM&VE&BE&AR\\ \midrule
Friedman, correlated&5.32&$+0.4$ (0.2)&$0.0$ (0.1)&$0.0$ (0.1)&$\mathbf{-0.1}$ (0.2)&$\mathbf{-0.1}$ (0.2)&$+4.3$ (0.4)&$+0.7$ (0.3)&$+2.8$ (0.4)\\
\quad with $t_3$ noise&5.46&$+0.2$ (0.1)&$-0.3$ (0.1)&$-0.1$ (0.0)&$\mathbf{-1.1}$ (0.2)&$-0.8$ (0.1)&$+2.7$ (0.4)&$-0.1$ (0.2)&$+1.9$ (0.4)\\
\quad with uneven noise&5.68&$+0.8$ (0.1)&$-0.4$ (0.2)&$-0.1$ (0.1)&$-2.4$ (0.2)&$-1.7$ (0.2)&$+1.1$ (0.4)&$-2.6$ (0.3)&$\mathbf{-7.5}$ (0.7)\\
Friedman, independent&5.51&$-0.1$ (0.1)&$-0.3$ (0.1)&$-0.1$ (0.0)&$-0.2$ (0.3)&$\mathbf{-0.4}$ (0.2)&$+6.8$ (0.5)&$+1.2$ (0.3)&$+1.7$ (0.4)\\
Friedman, irrelevant inputs&5.56&$+0.1$ (0.1)&$+0.3$ (0.2)&$0.0$ (0.0)&$-1.1$ (0.3)&$\mathbf{-1.2}$ (0.2)&$+4.5$ (0.6)&$+0.4$ (0.3)&$+1.5$ (0.4)\\
Sine, independent&4.84&$\mathbf{0.0}$ (0.0)&$\mathbf{0.0}$ (0.0)&$\mathbf{0.0}$ (0.0)&$+0.6$ (0.4)&$+0.2$ (0.2)&$+4.3$ (2.1)&$+1.1$ (0.6)&$+3.4$ (0.3)\\
Step, correlated&5.96&$-0.7$ (0.3)&$-0.4$ (0.1)&$0.0$ (0.0)&$-1.6$ (0.3)&$-0.8$ (0.2)&$+3.0$ (0.8)&$\mathbf{-3.4}$ (0.7)&$-2.3$ (0.5)\\
\midrule
\multicolumn{10}{l}{\emph{Plasmode designs on real inputs}}\\
California housing&6.03&$+0.2$ (0.1)&$-0.4$ (0.1)&$-0.5$ (0.2)&$\mathbf{-0.8}$ (0.2)&$-0.6$ (0.2)&$+2.2$ (0.4)&$\mathbf{-0.8}$ (0.3)&$+1.8$ (0.5)\\
Wine quality&5.08&$-0.1$ (0.1)&$-0.2$ (0.1)&$-0.1$ (0.1)&$\mathbf{-0.4}$ (0.2)&$\mathbf{-0.4}$ (0.2)&$+1.9$ (0.4)&$+0.1$ (0.2)&$+2.8$ (0.4)\\
Abalone&5.36&$-0.1$ (0.1)&$-0.6$ (0.1)&$-0.5$ (0.1)&$\mathbf{-1.0}$ (0.2)&$-0.9$ (0.2)&$+0.3$ (0.3)&$-0.9$ (0.2)&$+1.2$ (0.4)\\
Kin8nm&7.61&$0.0$ (0.0)&$-1.5$ (0.1)&$-2.2$ (0.2)&$\mathbf{-2.3}$ (0.3)&$-2.1$ (0.2)&$+7.3$ (2.0)&$-0.3$ (0.5)&$-1.6$ (0.5)\\
\bottomrule\end{tabular}
\end{table}

Coverage is between 89 and 91\% for every method, as Lemma~\ref{lem:conf} guarantees, so it says nothing about which shape is right. The differences in interval score are small because the noise dominates the width (Table~\ref{tab:conf}). The adversarial forest changes the score by less than 1\% in every design and makes it worse in five. FR improves the score in ten of the eleven designs, by up to 2.4\%, and it is worse only for the sine function. The virtual ensemble makes the score worse in every design, by 0.3 to 7.3\%, which is the price of its uneven variance. The residual model wins clearly in the design with uneven noise ($-7.5\%$), the only synthetic design in which the noise variance depends on $x$, and it is worse than a constant width in eight of the eleven designs. The plasmode designs have homoscedastic noise by construction, so they cannot reward a model of the noise. Table~\ref{tab:thirds} in Appendix~\ref{app:more} gives the coverage of these intervals in the thirds of test points with the narrowest and widest intervals.

\subsection{Comparison with the intervals of Fang, Tan and Hooker}\label{sec:fth}
\citet{fang2025} give confidence intervals for $f$ that come with a modified boosting algorithm, Boulevard boosting with dropout (BRAT-D). In each round a random subset of the earlier trees is dropped, a tree is fitted to the residuals of the rest on a subsample, and the prediction is a scaled average of all trees. As the number of rounds grows, the prediction converges to a kernel ridge regression whose weight vector $\hat r(x)$ is estimated from the fitted trees. Their interval for $f(x)$ is
\[\hat f(x)\pm z\,s\,\hat\sigma\,\|\hat r(x)\|,\qquad s=(1+\lambda q)/\lambda,\]
where $\lambda$ is the learning rate, $q$ is one minus the dropout rate, $s$ undoes the shrinkage of the limit, and $\hat\sigma^2$ is the mean squared residual on held-out data. The interval has no term for bias, which their assumptions make negligible. For finite samples they rescale all widths by a common factor $c$, which takes the place of $z$ and is chosen so that the prediction interval $\hat f(x)\pm c\,\{\hat\sigma^2+s^2\hat\sigma^2\|\hat r(x)\|^2\}^{1/2}$ covers 90\% of a calibration set.

We implemented BRAT-D following the authors' code, with scikit-learn trees, 200 rounds and a subsampling rate of 0.8, and computed $\hat r(x)$ exactly rather than with the Nystr\"om approximation they use for large $n$. The 200 calibration points of each data set give $\hat\sigma^2$ and $c$. The settings of their coverage experiments (depth 4, $\lambda=0.6$, dropout rate 0.3) fit our designs poorly, so we also chose the depth, $\lambda$ and the dropout rate for each design by five-fold cross-validation on three separate pilot data sets, over depths 4, 6 and 8, $\lambda\in\{0.3,0.6,0.9\}$ and dropout rates 0.1 and 0.3. In three designs we checked, extending the grid to depth 12, $\lambda=0.99$, dropout rate 0.02 or 500 rounds changed the error by at most 2\%. Table~\ref{tab:fth} reports the tuned version, and Table~\ref{tab:fthdef} in Appendix~\ref{app:more} the published settings. The true error of BRAT-D is estimated from 600 further training samples, as for CatBoost. The comparison is between two complete procedures with different means, so each is judged against the error of its own mean.

\begin{table}[tbp]\centering\scriptsize\setlength{\tabcolsep}{2.5pt}
\caption{Comparison with BRAT-D of \citet{fang2025} with settings chosen by cross-validation. RMSE: root mean squared error of CatBoost (CB) and BRAT-D (BD). Bias: percent of the mean squared error of BRAT-D that is systematic. Var/MSE: average variance of the BRAT-D interval divided by the actual mean squared error of BRAT-D. Rank: mean rank correlation per data set between a shape and the true error variance of its own mean, FR for CatBoost and $\|\hat r(x)\|^2$ for BRAT-D. Coverage of $f$ at test inputs and of the 15 regional averages, in percent at nominal 90\%: FR with the estimated noise variance, and BRAT-D with $z$ and with the calibrated factor (adj.). Score: percent change in the interval score of split conformal intervals for $Y$, relative to CatBoost with a constant width. In the RMSE, rank and score columns the better of each pair is in bold.}\label{tab:fth}
\begin{tabular}{lccccccccccccc}\toprule
&\multicolumn{2}{c}{RMSE}&Bias&Var/&\multicolumn{2}{c}{Rank}&\multicolumn{3}{c}{Coverage of $f$}&\multicolumn{2}{c}{Regions}&\multicolumn{2}{c}{Score}\\ \cmidrule(lr){2-3}\cmidrule(lr){6-7}\cmidrule(lr){8-10}\cmidrule(lr){11-12}\cmidrule(lr){13-14}
Design&CB&BD&BD&MSE&FR&BD&FR&BD&BD adj.&FR&BD&FR&BD\\ \midrule
Friedman, correlated&$\mathbf{0.79}$&1.36&61&0.06&$\mathbf{+0.41}$&$+0.22$&89&32&31&85&52&$\mathbf{-0.1}$&$+33.9$\\
\quad with $t_3$ noise&$\mathbf{0.79}$&1.36&54&0.10&$\mathbf{+0.44}$&$+0.25$&89&40&37&86&60&$\mathbf{-1.1}$&$+31.8$\\
\quad with uneven noise&$\mathbf{0.81}$&1.36&55&0.09&$\mathbf{+0.49}$&$+0.18$&89&40&39&86&52&$\mathbf{-2.4}$&$+28.3$\\
Friedman, independent&$\mathbf{0.86}$&1.90&65&0.07&$\mathbf{+0.49}$&$+0.21$&92&34&32&93&54&$\mathbf{-0.2}$&$+63.7$\\
Friedman, irrelevant inputs&$\mathbf{0.85}$&1.87&63&0.08&$\mathbf{+0.54}$&$+0.23$&88&36&34&78&53&$\mathbf{-1.1}$&$+60.1$\\
Sine, independent&0.59&$\mathbf{0.53}$&16&0.20&$+0.51$&$\mathbf{+0.59}$&20&51&50&20&92&$+0.6$&$\mathbf{-2.7}$\\
Step, correlated&$\mathbf{0.91}$&1.01&41&0.09&$+0.48$&$\mathbf{+0.75}$&66&73&63&62&81&$\mathbf{-1.6}$&$+10.3$\\
\midrule
\multicolumn{14}{l}{\emph{Plasmode designs on real inputs}}\\
California housing&$\mathbf{0.84}$&1.09&70&0.06&$\mathbf{+0.43}$&$+0.37$&86&33&31&92&74&$\mathbf{-0.8}$&$+11.8$\\
Wine quality&0.63&$\mathbf{0.62}$&75&0.04&$\mathbf{+0.67}$&$+0.32$&90&28&27&86&75&$\mathbf{-0.4}$&$+0.4$\\
Abalone&$\mathbf{0.61}$&$\mathbf{0.61}$&65&0.07&$\mathbf{+0.59}$&$+0.31$&88&35&33&78&72&$\mathbf{-1.0}$&$-0.9$\\
Kin8nm&$\mathbf{1.49}$&1.70&78&0.05&$\mathbf{+0.35}$&$+0.16$&80&30&29&87&67&$\mathbf{-2.3}$&$+9.0$\\
\bottomrule\end{tabular}
\end{table}

With its settings tuned, BRAT-D is less accurate than CatBoost in eight of the eleven designs, by a factor of 1.7 to 2.2 in the Friedman designs (Table~\ref{tab:fth}). It is more accurate for the sine function, and the two are within 2\% of each other on the wine quality and abalone plasmodes. Outside the sine and step designs, 54 to 78\% of the mean squared error of BRAT-D is systematic, against 39 to 75\% for CatBoost. The variance in its interval accounts for only 4 to 20\% of its mean squared error. Its intervals therefore cover $f$ at 28 to 40\% of test inputs in the Friedman and plasmode designs, at 51\% for the sine function and at 73\% for the step function. The calibrated factor does not help. It is fitted to the response, whose interval is dominated by the noise, and it is smaller than $z$, so it lowers the coverage of $f$ slightly. The regional averages are covered more often, in 52 to 92\% of cases. With the CatBoost mean, FR intervals cover $f$ at 80 to 92\% of test inputs in nine designs. They do worse in the sine and step designs, where our noise estimate fails (Section~\ref{sec:resnoise}), and in the sine design BRAT-D covers more (51 against 20\%). As a shape, $\|\hat r(x)\|^2$ ranks the error of BRAT-D less well than FR ranks the error of CatBoost in nine designs, with mean rank correlations of 0.16 to 0.37 against 0.35 to 0.67, and better in the sine and step designs. For intervals on the response, the conformal interval score of BRAT-D is 28 to 64\% higher than that of CatBoost in the Friedman designs, because its mean is less accurate, and its own variance term changes its score by at most 1\% relative to a constant width. With the published settings BRAT-D is less accurate still, and its intervals cover $f$ at 15 to 33\% of test inputs outside the step design (Table~\ref{tab:fthdef}).

These results do not contradict the theory of \citet{fang2025}, which is asymptotic and assumes that the bias is negligible relative to the standard error. At $n=500$ with unit noise, and for the regression functions we use, it is not. The same issue limits our own intervals, which miss the systematic part of the error, but our scale is estimated from held-out residuals and therefore includes the bias on average.

\subsection{Forward-reverse CatBoost as the mean}\label{sec:frbmean}
\begin{table}[tbp]\centering\scriptsize
\caption{Ordinary CatBoost (CB) and forward-reverse CatBoost (FRB) as the mean, each with the FR covariance of its own trees. Rank correlation (per data set), bias share and regional coverage are measured against the actual error of each mean. Regional coverage uses the known $\sigma^2$, and the change in score is relative to a constant width with the same mean.}\label{tab:frb}
\begin{tabular}{lcccccccccc}\toprule
&\multicolumn{2}{c}{RMSE of $f$}&\multicolumn{2}{c}{Bias (\%)}&\multicolumn{2}{c}{Rank corr., FR}&\multicolumn{2}{c}{Regional, FR}&\multicolumn{2}{c}{Change in score, FR (\%)}\\ \cmidrule(lr){2-3}\cmidrule(lr){4-5}\cmidrule(lr){6-7}\cmidrule(lr){8-9}\cmidrule(lr){10-11}
Design&CB&FRB&CB&FRB&CB&FRB&CB&FRB&CB&FRB\\ \midrule
Friedman, correlated&0.79&0.79&39&30&$+0.41$&$+0.51$&87&88&$-0.1$ (0.2)&$-0.1$ (0.2)\\
\quad with $t_3$ noise&0.78&0.77&39&30&$+0.44$&$+0.53$&86&86&$-1.1$ (0.2)&$-1.2$ (0.2)\\
\quad with uneven noise&0.79&0.79&39&30&$+0.49$&$+0.52$&89&87&$-2.4$ (0.2)&$-2.4$ (0.2)\\
Friedman, independent&0.85&0.85&43&35&$+0.49$&$+0.60$&91&90&$-0.2$ (0.3)&$-0.1$ (0.3)\\
Friedman, irrelevant inputs&0.85&0.85&41&32&$+0.54$&$+0.65$&82&81&$-1.1$ (0.3)&$-1.0$ (0.3)\\
Sine, independent&0.59&0.63&28&17&$+0.51$&$+0.64$&88&88&$+0.6$ (0.4)&$+0.6$ (0.3)\\
Step, correlated&0.92&0.94&58&48&$+0.48$&$+0.53$&90&89&$-1.6$ (0.3)&$-1.6$ (0.3)\\
\midrule
\multicolumn{11}{l}{\emph{Plasmode designs on real inputs}}\\
California housing&0.84&0.86&57&45&$+0.43$&$+0.51$&93&93&$-0.8$ (0.2)&$-1.2$ (0.2)\\
Wine quality&0.63&0.69&50&39&$+0.67$&$+0.72$&85&86&$-0.4$ (0.2)&$-0.7$ (0.2)\\
Abalone&0.61&0.68&48&36&$+0.59$&$+0.63$&82&81&$-1.0$ (0.2)&$-1.4$ (0.2)\\
Kin8nm&1.49&1.48&75&67&$+0.35$&$+0.43$&92&92&$-2.3$ (0.3)&$-2.5$ (0.3)\\
\bottomrule\end{tabular}
\end{table}

With forward-reverse CatBoost as the mean, the FR covariance is the exact posterior covariance of the mean it accompanies. The cost is accuracy. Forward-reverse CatBoost matches CatBoost in the Friedman designs and on kin8nm, but its error is 3 to 11\% larger in the other designs (Table~\ref{tab:frb}). The reverse pass doubles the number of boosting steps, and with 300 trees at learning rate 0.1 this overfits when $f$ is simple or the inputs are real. In return, a smaller share of its error is bias (by 8 to 12 points), and the FR covariance agrees better with its actual error, with per-data-set rank correlations 0.03 to 0.13 higher. Regional coverage and the interval score change little.

\subsection{Sample size}\label{sec:size}
\begin{table}[tbp]\centering\scriptsize
\caption{Sample size, averages over 10 data sets with Gaussian noise. $R_n$ is the error of the final CatBoost model and $\rho_n$ is the fold-size distortion of Proposition~\ref{prop:fold}, measured by refitting on a random 80\% of the same data; its standard errors are at most 0.04. For AF the forest and $\lambda$ are kept fixed; for FR the trees are those of CatBoost refitted to the 80\%.}\label{tab:lc}
\begin{tabular}{lcccccccc}\toprule
&\multicolumn{4}{c}{Friedman, correlated}&\multicolumn{4}{c}{Friedman, independent}\\ \cmidrule(lr){2-5}\cmidrule(lr){6-9}
$n$&250&500&1000&2000&250&500&1000&2000\\ \midrule
$R_n$&1.26&0.61&0.33&0.20&1.58&0.82&0.43&0.23\\
$\hat\sigma^2$, AF&1.50&1.02&0.92&0.96&1.68&0.83&0.55&0.41\\
$\hat\sigma^2$, AC&0.77&0.96&1.03&1.26&0.39&1.18&1.51&1.55\\
$\hat\sigma^2$, AC-FR&1.78&1.79&1.95&1.51&2.23&1.83&2.09&1.97\\
$\tr(S)/(nR_n)$, AF&0.43&0.99&1.78&2.81&0.42&0.95&1.95&3.77\\
Balance, AF&$+0.41$&$+0.03$&$-0.21$&$-0.22$&$+0.44$&$-0.21$&$-1.05$&$-2.62$\\
Balance, AC&$-0.18$&$-0.03$&$+0.12$&$+1.27$&$-0.39$&$+0.22$&$+1.30$&$+2.45$\\
Balance, AC-FR&$+0.67$&$+1.30$&$+2.85$&$+2.53$&$+0.79$&$+1.03$&$+2.66$&$+4.32$\\
$\rho_n$, AF&1.07&1.03&1.05&1.05&1.10&1.03&1.05&1.05\\
$\rho_n$, FR&1.03&0.98&0.99&0.97&1.07&0.99&0.98&0.98\\
\bottomrule
\end{tabular}
\end{table}
The fold-size distortion is small. The error of CatBoost rises by 19 to 27\% when it is fitted to 80\% of the data. For the AF shape the variance rises by less, so the scale is too large by 3 to 10\%, or 2 to 5\% in interval width. For FR the trees are refitted with the data, the shape shrinks at about the same rate as the error, and $\rho_n$ lies between 0.97 and 1.07 (Table~\ref{tab:lc}).

The rate formula in Proposition~\ref{prop:fold} requires the kernel and $\lambda$ to be held fixed as the sample shrinks, which is what happens within the folds. Learning curves across separate values of $n$, with the forest and $\lambda$ chosen again each time, do not measure $\rho_n$, because the units of $C_\lambda$ change with $\lambda$.

The noise estimate is the larger concern, and its balance does not improve with $n$. The error $R_n$ falls at a rate of about $n^{-0.9}$, so $nR_n$ grows slowly, while $\tr(S)$ keeps growing. With independent inputs the AF estimate falls to 0.41 at $n=2000$, while the AC estimate rises to 1.55. The two response-free estimates therefore err in opposite directions, and both by amounts several times $R_n$. AC-FR overstates the noise at every sample size. The conditions of Theorem~\ref{thm:cancel} are a real restriction in these designs and not a technicality. The small grids of leaf sizes and depths may be part of the cause, and a wider search is needed.

\subsection{Computational cost}
For one data set with $n=500$ and 600 query inputs, on one CPU thread, fitting the CatBoost mean takes about 0.4 seconds. Writing the reverse pass into the model takes 0.02 seconds, and the full $600\times600$ FR covariance about 1 second. The smoother covariance, which we compute with dense matrices, takes about 4 seconds. Building the AF, AC and AC-FR shapes, including the choice of tuning parameters by marginal likelihood, takes between 3 and 6 seconds each, and these costs are dominated by the $O(n^3)$ kernel computations. The bootstrap ensemble requires ten additional CatBoost fits for the model and ten for each fold, 60 fits in all, and the virtual ensemble requires one additional fit for the model and one for each fold. Apart from the folds, which every shape needs for the scale, FR is the cheapest shape that is not constant. BRAT-D with 200 rounds, including the exact weight vectors $\hat r(x)$ at 600 inputs, takes about 2 seconds, most of it in forming the $n\times n$ kernel matrix and solving with it.

\section{Real responses}\label{sec:real}
We now use the four data sets with their real responses. Each run draws 500 training records, 200 calibration records and 2000 test records at random without replacement, with 40 runs per data set. The true $f$ is unknown, so we compare the noise estimates with a reference and evaluate the conformal intervals for $Y$. The reference is the out-of-fold mean squared error of the large CatBoost model of Section~\ref{sec:num} on all records. It contains that model's own error, so it is an upper reference for $\sigma^2$ and not the true value.

\begin{table}[tbp]\centering\scriptsize
\caption{Real responses: noise estimates and test error. The response is standardized. ``Reference'' is the out-of-fold error of a large CatBoost model on all records. $\hat\sigma^2$ is the mean (standard deviation) over 40 runs with 500 training records. The last two columns give the test mean squared error of CatBoost (CB) and forward-reverse CatBoost (FRB).}\label{tab:realnoise}
\begin{tabular}{lccccccc}\toprule
&&&\multicolumn{3}{c}{$\hat\sigma^2$}&\multicolumn{2}{c}{Test MSE}\\ \cmidrule(lr){4-6}\cmidrule(lr){7-8}
Data set&Records&Reference&AF&AC&AC-FR&CB&FRB\\ \midrule
California housing&20640&0.15&0.16 (0.05)&0.16 (0.05)&0.20 (0.05)&0.27&0.27\\
Wine quality&5318&0.62&0.47 (0.09)&0.53 (0.06)&0.59 (0.08)&0.72&0.76\\
Abalone&4177&0.46&0.37 (0.07)&0.36 (0.05)&0.39 (0.04)&0.50&0.53\\
Kin8nm&8192&0.13&0.14 (0.11)&0.12 (0.05)&0.20 (0.02)&0.42&0.42\\
\bottomrule\end{tabular}
\end{table}

\begin{table}[tbp]\centering\scriptsize\setlength{\tabcolsep}{3pt}
\setlength{\tabcolsep}{2pt}\caption{Real responses: split conformal intervals at 90\% with 200 calibration records and the CatBoost mean. Coverage is 90 or 91\% for every method. The columns are as in Table~\ref{tab:conf}.}\label{tab:realconf}
\begin{tabular}{lccccccccc}\toprule
&&\multicolumn{5}{c}{Error covariance plus constant noise}&\multicolumn{2}{c}{Ensembles}&Noise model\\ \cmidrule(lr){3-7}\cmidrule(lr){8-9}\cmidrule(lr){10-10}
Data set&Co&AF&AC&AC-FR&FR&SM&VE&BE&AR\\ \midrule
California housing&2.43&$-0.1$ (0.0)&$-1.3$ (0.1)&$-1.4$ (0.1)&$-3.4$ (0.2)&$-2.1$ (0.1)&$+0.4$ (0.7)&$-5.3$ (0.2)&$\mathbf{-9.4}$ (0.4)\\
Wine quality&3.69&$-0.2$ (0.0)&$-0.5$ (0.0)&$-0.5$ (0.1)&$\mathbf{-1.1}$ (0.1)&$-0.7$ (0.1)&$+2.1$ (0.3)&$-0.7$ (0.1)&$+0.5$ (0.2)\\
Abalone&3.38&$-1.2$ (0.1)&$-1.3$ (0.1)&$-1.0$ (0.1)&$-2.9$ (0.2)&$-1.9$ (0.1)&$-1.6$ (0.3)&$-5.0$ (0.3)&$\mathbf{-8.9}$ (0.4)\\
Kin8nm&2.78&$-0.1$ (0.0)&$-1.4$ (0.1)&$-2.0$ (0.2)&$-1.6$ (0.3)&$-1.4$ (0.2)&$+13.5$ (2.3)&$-0.1$ (0.5)&$\mathbf{-5.1}$ (0.2)\\
\bottomrule\end{tabular}
\end{table}

On California housing the AF and AC noise estimates match the reference closely, and on kin8nm they match it on average, although the AF estimate varies widely between runs (Table~\ref{tab:realnoise}). On wine quality and abalone all estimates are below the reference. Part of this gap may be the error of the large model, so these two data sets do not show by themselves that the noise is understated. AC-FR gives the largest estimate on all four data sets, as it did in the simulations.

Conformal coverage is between 89 and 91\% throughout (Table~\ref{tab:realconf}). Among the error covariances, FR gives the largest improvement in interval score on three of the four data sets, between 1.1 and 3.4\%, and the smoother covariance comes second on those three. The residual model does much better on three data sets, improving the score by 9.4\% on California housing, 8.9\% on abalone and 5.1\% on kin8nm, and the bootstrap ensemble improves it by about 5\% on California housing and abalone. On wine quality the residual model is slightly worse than a constant width and FR is best. The virtual ensemble makes the score worse on three of the four data sets, by 13.5\% on kin8nm, and improves it only on abalone. The coverage by thirds shows what calibration with a constant noise variance does not fix. On California housing and abalone the FR intervals cover 93 or 94\% where they are narrowest and 87\% where they are widest, so the width points in the right direction but does not vary enough. The residual-model intervals cover between 89 and 92\% in both thirds on all four data sets except wine quality, where they cover 88 and 93\% (Table~\ref{tab:thirds}). Real responses have a noise variance that depends on the inputs, and for intervals on $Y$ that matters more than the shape of the error in $f$. Forward-reverse CatBoost has a test error similar to that of CatBoost on California housing and kin8nm and about 5\% larger on wine quality and abalone.

\begin{table}[tbp]\centering\scriptsize\setlength{\tabcolsep}{3pt}
\caption{Real responses: comparison with BRAT-D of \citet{fang2025} with settings chosen by cross-validation. Test MSE of CatBoost (CB) and BRAT-D (BD); coverage in percent of the BRAT-D prediction interval with the calibrated factor (adj.); and percent change in interval score relative to the split conformal interval of CatBoost with a constant width, for CatBoost with FR or AR widths and for BRAT-D with the calibrated factor or with split conformal calibration (conf.). The lowest change in each row is in bold.}\label{tab:fthreal}
\begin{tabular}{lccccccc}\toprule
&\multicolumn{2}{c}{Test MSE}&Coverage&\multicolumn{4}{c}{Change in interval score}\\ \cmidrule(lr){2-3}\cmidrule(lr){5-8}
Data set&CB&BD&BD adj.&CB, FR&CB, AR&BD adj.&BD conf.\\ \midrule
California housing&$\mathbf{0.265}$&0.335&90&$-3.4$&$\mathbf{-9.4}$&$+12.2$&$+12.3$\\
Wine quality&$\mathbf{0.718}$&0.720&90&$\mathbf{-1.1}$&$+0.5$&$+1.0$&$+1.1$\\
Abalone&$\mathbf{0.503}$&0.512&90&$-2.9$&$\mathbf{-8.9}$&$+1.2$&$+1.3$\\
Kin8nm&$\mathbf{0.422}$&0.509&89&$-1.6$&$\mathbf{-5.1}$&$+9.0$&$+9.1$\\
\bottomrule\end{tabular}
\end{table}

BRAT-D, tuned in the same way on pilot samples, is less accurate than CatBoost on all four data sets, by 26\% in mean squared error on California housing, 21\% on kin8nm and less than 2\% on wine quality and abalone (Table~\ref{tab:fthreal}). Its calibrated prediction intervals cover 89 or 90\% of test responses, and their interval score is 1.0 to 12.2\% higher than that of CatBoost with a constant width, mostly because of the less accurate mean.

\section{Discussion}\label{sec:disc}
\subsection{Summary of the evidence}
Table~\ref{tab:scope} separates what is proved from what is only observed.

\begin{table}[tbp]\centering\small
\caption{What is established and what is not.}\label{tab:scope}
\begin{tabular}{p{0.42\textwidth}p{0.52\textwidth}}\toprule
Claim&Status\\ \midrule
Response-free trees give an exact posterior that uses all the data&Proved for the leaf model with Gaussian noise and fixed $(\lambda,\sigma^2)$ (Proposition~\ref{prop:post}); applies to AF and AC\\
Forward-reverse boosting is a posterior mean at every input&Proved for fixed splits (Theorem~\ref{thm:frb}); a consequence of the symmetry of the SSOR sweep (Remark~\ref{rem:known})\\
CatBoost, given its splits, is the forward pass&Verified numerically for CatBoost 1.2.10 on a CPU with squared error and default settings; a property of the software, not a theorem\\
Ordinary boosting is such a posterior mean&Ruled out in general for zero-mean Gaussian priors with independent equal-variance noise (Remark~\ref{rem:frb}); other Bayesian models are not excluded\\
The error scale is consistent&Proved for the fold models and fixed $\lambda$ under balance (Theorem~\ref{thm:cancel}); for the final model it also needs $\rho_n\to1$ (Proposition~\ref{prop:fold}); not proved for $\lambda$ chosen by marginal likelihood\\
Balance holds&Assumed; fails in the sine and step designs, and for AC-FR in every synthetic design\\
Coverage of $f$&Observed only; no lower bound holds without a correct shape (Proposition~\ref{prop:cover})\\
The adversarial random forest captures the geometry of boosting errors&Not supported\\
Covariances from the fitted CatBoost trees describe a single model's error best&Observed in nine of eleven designs against ten-member ensembles; a 50-member bootstrap ensemble is as good or better in six; ensembles describe the average error shape better\\
Any shape captures the systematic error&Not supported; 28 to 75\% of the error is systematic\\
The intervals of \citet{fang2025} cover $f$ at this sample size&Not observed in our designs: 28 to 73\% at nominal 90\% with tuned settings, because the bias of BRAT-D dominates its error\\
Coverage of $Y$ on average over $x$&Proved for split conformal (Lemma~\ref{lem:conf}); widths from a noise model are sharper on real data\\ \bottomrule
\end{tabular}
\end{table}

The two uses of response-free trees fare differently. Separating the prediction error from the noise with held-out residuals and a response-free noise estimate works when the response-free trees can represent the regression function, and Theorem~\ref{thm:cancel} states precisely when. Using the same trees for the shape of the error covariance works poorly with an adversarial random forest and somewhat better with adversarial CatBoost. The trees of the fitted CatBoost model carry the most information about where that model errs. Because CatBoost is the forward pass of Theorem~\ref{thm:frb} once its splits are fixed, the theorem turns these trees into an exact covariance, and a reverse pass makes that covariance the posterior covariance of the mean it accompanies, at some cost in accuracy.

Adversarial CatBoost gives a complete Gaussian model whose splits never see the response. As a source of shape it is better than the adversarial random forest. As a source of the noise variance its full Gaussian version fails in the synthetic designs, because the marginal likelihood is maximized by a model that cannot fit $f$. A response-free model estimates the noise well only if its prior puts enough mass near the regression function.

\subsection{Limitations}
Several limitations qualify these conclusions. The consistency result assumes the balance condition and a stability condition on the fold models, and it does not cover tuning parameters chosen by marginal likelihood. The experiments show that balance can fail. The shapes from the fitted trees, FR and SM, use splits chosen with the response, so the Gaussian model behind FR is not a model for the data that chose them, and their good performance is an empirical finding. The plasmode regression functions are themselves CatBoost models built from oblivious trees, which may favour shapes built from CatBoost trees. The synthetic designs, where $f$ is not a tree ensemble except in the step design, show the same ranking, which suggests that this effect is not decisive. The plasmode noise is homoscedastic by construction, so the plasmode designs cannot reward a model of the noise. The main experiments use one training size ($n=500$) and one setting of CatBoost, and the real data sets were subsampled to that size. The ensemble baselines use ten members, and the 50-member check covers the per-data-set rank correlation only. The comparison with \citet{fang2025} uses one sample size and a small tuning grid, computes $\hat r(x)$ exactly, and judges an asymptotic method at $n=500$ with unit noise, where bias is large; their own coverage experiments use much smaller noise. We have not compared with methods that target the response, such as NGBoost, probabilistic gradient boosting machines or the instance-based method of \citet{brophy2022}, because they do not produce an error covariance for $f$.

\subsection{Practical guidance and open problems}
For the error of a single fitted CatBoost model, the FR covariance of its own trees is the most informative shape we found that requires no refitting beyond the folds needed for the scale. A bootstrap ensemble of fifty or more models is a reasonable alternative when its cost is acceptable, but its variance should be checked with the diagnostic $\cD$, and the virtual ensemble's variance should not be used for intervals without such a check. The scale should be estimated from held-out residuals and a noise estimate from response-free trees, and the noise estimate should be treated with suspicion when estimates from different response-free trees disagree, as AF and AC do in several of our designs. Regional quantities should not be computed with leaf counts or the smoother covariance, which assume too much positive dependence. For intervals on a new response, the error covariance matters less than a model of the noise variance.

Four problems remain open. The first is a noise estimate that adapts to the relevant inputs without the selection bias of Proposition~\ref{prop:select}, for example by growing trees on one part of the data and estimating the noise on another. The second is a model for the systematic part of the error, which is the largest part in most of our designs. The third is uniform control over $\lambda$ and $\eta$ in Theorem~\ref{thm:cancel}. The fourth is a combination of the error covariance with an input-dependent noise model, which our results suggest is needed for intervals on real responses.

\section*{Data and code availability}
All data sets are public: California housing through scikit-learn, and wine quality, abalone and kin8nm through OpenML. The experiments use CatBoost 1.2.10, arfpy and scikit-learn 1.10, and our reimplementation of BRAT-D \citep{fang2025} follows the authors' published code. Code that reproduces every table, together with the numerical checks of Appendix~\ref{app:checks}, is provided with this article.

\bibliographystyle{plainnat}
\bibliography{references}

\appendix
\section{Proofs}\label{app:proofs}
\begin{proof}[Proof of Proposition~\ref{prop:post}]
Given $(X,U)$ the splits are fixed, and by assumption this conditioning leaves the laws of $\beta$ and $\varepsilon$ unchanged. For test inputs with feature matrix $\Phi_*$, the vector $(\Phi_*\beta,y)$ is jointly Gaussian with $\Cov(\Phi_*\beta,y)=\tau^2\Phi_*\Phi\T$ and $\Var(y)=\tau^2K+\sigma^2I$. Gaussian conditioning gives the mean and \eqref{eq:cov}. The second form follows from $\Phi\T(\Phi\Phi\T+\lambda I)\inv=(\Phi\T\Phi+\lambda I)\inv\Phi\T$, which gives $\tau^2[I-\Phi\T(K+\lambda I)\inv\Phi]=\tau^2\lambda(\Phi\T\Phi+\lambda I)\inv$.
\end{proof}

\begin{proof}[Proof of Proposition~\ref{prop:select}]
Constants lie in the range of each $\Pi_j$, so $\E\|(I-\Pi_j)y\|^2=\sigma^2(n-q)$. Since $\min_j\hat\sigma_j^2\le\hat\sigma_1^2$, with strict inequality when $\varepsilon\T(\Pi_2-\Pi_1)\varepsilon>0$, it suffices that this event has positive probability. The symmetric matrix $\Pi_2-\Pi_1$ is nonzero and has trace zero, because both projections have rank $q$. It therefore has a positive eigenvalue, and the event has positive probability.
\end{proof}

\begin{proof}[Proof of Proposition~\ref{prop:mf}]
The posterior is $\N(\mu,\Lambda_\beta\inv)$ with precision $\Lambda_\beta=\sigma^{-2}(\Phi\T\Phi+\lambda I)$. For $q=\N(m,\diag(v))$,
\[
2\KL(q\,\|\,p)=\sum_j(\Lambda_\beta)_{jj}v_j-\sum_j\log v_j+(m-\mu)\T\Lambda_\beta(m-\mu)+\text{const},
\]
which is minimized at $m=\mu$ and $v_j=1/(\Lambda_\beta)_{jj}=\sigma^2/(n_{t\ell}/T+\lambda)$. Summing $v_j\phi_j(x)\phi_j(x')$ over the leaves gives \eqref{eq:mf}. When $T=1$, $\Phi\T\Phi$ is diagonal and the approximation is exact.
\end{proof}

\begin{proof}[Proof of Theorem~\ref{thm:frb}]
(a) Write $Q=W\inv+L$. In the forward pass the leaf values of tree $t$ are set to $w_t=W_t(Z_t\T y-\sum_{s<t}G_{ts}w_s)$, that is, $Qw=Z\T y$, so the forward pass gives $w=Q\inv Z\T y$. The reverse pass starts from the residual $y-Zw$ and visits the trees in the opposite order, so it adds $Q^{-\top}Z\T(y-Zw)$. The total is $MZ\T y$ with
\[
M=Q\inv+Q^{-\top}(I-GQ\inv)=Q^{-\top}(Q\T+Q-G)Q\inv,\qquad N:=Q+Q\T-G=2W\inv-D .
\]
The diagonal matrix $N$ has entries $2(n_{t\ell}+\gamma)/\eta-n_{t\ell}>0$, so $M$ is symmetric and positive definite. Next,
\[
M\inv-G=QN\inv Q\T-Q-Q\T+N=(Q-N)N\inv(Q-N)\T .
\]
Here $Q-N=L-(W\inv-D)$ is block lower triangular, and its diagonal blocks are diagonal with entries $n_{t\ell}-(n_{t\ell}+\gamma)/\eta<0$. It is therefore invertible, and $\Lambda$ is positive definite.

(b) The posterior precision of $w$ is $\sigma^{-2}(G+\Lambda)=\sigma^{-2}M\inv$, so $w\mid y\sim\N(MZ\T y,\sigma^2M)$. Apply $z(\cdot)\T$ and use (a).

(c) $\bar S=ZMZ\T$ follows from (a). The forward pass multiplies the residual by $B=(I-W_{(T)})\cdots(I-W_{(1)})$ with $W_{(t)}=Z_tW_tZ_t\T$, so $S_b=I-B$. Each factor is symmetric, so the reverse pass multiplies the residual by $B\T$, and $\bar S=I-B\T B=S_b+S_b\T-S_b\T S_b$. The eigenvalues of $W_{(t)}$ are zero or $\eta n_{t\ell}/(n_{t\ell}+\gamma)<1$, so every factor has eigenvalues in $(0,1]$. Hence $B$ is invertible with $\|B\|\le1$, and $\bar S$ has eigenvalues in $[0,1)$. By (b), $\bar S=\bar K(\bar K+\sigma^2I)\inv$, where $\bar K=\sigma^2Z\Lambda\inv Z\T$ is the prior covariance at the training points. Solving gives $\bar K=\sigma^2\bar S(I-\bar S)\inv$, and the posterior covariance $\sigma^2ZMZ\T$ equals $\sigma^2\bar S$.
\end{proof}

\begin{proof}[Proof of Corollary~\ref{cor:decomp}]
By the definition of $\Lambda$, $M=M(G+\Lambda)M=MGM+M\Lambda M$. Since $\bar s(x)\T\bar s(x')=z(x)\T MZ\T ZMz(x')=z(x)\T MGMz(x')$, this gives the decomposition. For fixed $w$, $\Var(y\mid w)=\sigma^2I$, so the covariance of $\bar s(x)\T y$ and $\bar s(x')\T y$ is $\sigma^2\bar s(x)\T\bar s(x')$. Also $\E[\bar s(x)\T y\mid w]=z(x)\T MGw$, and $MG-I=M(G-M\inv)=-M\Lambda$, so $b(x)=-z(x)\T M\Lambda w$. With $\Var(w)=\sigma^2\Lambda\inv$, $\E_w[b(x)b(x')]=\sigma^2z(x)\T M\Lambda\Lambda\inv\Lambda Mz(x')=\sigma^2z(x)\T M\Lambda Mz(x')$.
\end{proof}

\begin{proof}[Proof of Proposition~\ref{prop:noise}]
(a) $\Var(y)=\tau^2(K+\lambda I)=\sigma^2A\inv$, so $\E[y\T Ay]=\sigma^2\tr(I)=n\sigma^2$. Up to a constant, minus twice the log marginal likelihood is $n\log\sigma^2-\log\det A+y\T Ay/\sigma^2$, which is minimized in $\sigma^2$ at \eqref{eq:sig}. With centering the expectation is $\sigma^2\tr(HAHA\inv)/n$, which differs from $\sigma^2$ in general. (b) $\E[y\T Ay\mid X,U]=f\T Af+\sigma^2\tr(A)$ and $\tr(A)=n-\tr(S)$.
\end{proof}

\begin{proof}[Proof of Theorem~\ref{thm:cancel}]
(a) Since $r_i=e_i+\varepsilon_i$, $\sum_ir_i^2=\sum_ie_i^2+2\sum_ie_i\varepsilon_i+\varepsilon\T\varepsilon$. Also $y\T Ay=f\T Af+2f\T A\varepsilon+\varepsilon\T\varepsilon-\varepsilon\T S\varepsilon$. Subtract and divide by $n$.

(b) Take one fold. Given the data outside it and the inputs inside it, the terms $e_i\varepsilon_i$ are independent with mean zero, so $\E(\sum_{i\in j}e_i\varepsilon_i)^2=\sum_{i\in j}\E[e_i^2\varepsilon_i^2]\le\bar\sigma^2n\bar R_n/J$. Summing over the $J$ folds, $\frac1n\sum_ie_i\varepsilon_i=O_p(\sqrt{\bar R_n/n})=\bar R_n\,O_p((n\bar R_n)^{-1/2})=o_p(\bar R_n)$. Given $(X,U)$, $f\T A\varepsilon$ has mean zero and variance at most $\bar\sigma^2f\T A^2f=o_p((n\bar R_n)^2)$, so $f\T A\varepsilon/n=o_p(\bar R_n)$. Dividing \eqref{eq:identity} by $\bar R_n$ gives the display. If its right-hand side tends to one, $\Rraw>0$ with probability tending to one, so taking the positive part changes nothing asymptotically; the converse holds for the same reason.

(c) Since $A^2\preceq A$, $f\T A^2f\le f\T Af=\sigma^2\tr(S)+o_p(n\bar R_n)=O_p(n\bar R_n)$, which is $o_p((n\bar R_n)^2)$, so (b) applies. It remains to show that $\varepsilon\T S\varepsilon-\sigma^2\tr(S)=o_p(n\bar R_n)$. The off-diagonal part $\sum_{i\ne k}S_{ik}\varepsilon_i\varepsilon_k$ has conditional mean zero and conditional variance $2\sigma^4\sum_{i\ne k}S_{ik}^2\le2\sigma^4\tr(S^2)\le2\sigma^4\tr(S)$, so it is $O_p(\sqrt{n\bar R_n})=o_p(n\bar R_n)$. The diagonal part is $\tr(S)\sum_iu_i(\varepsilon_i^2-\sigma^2)$ with weights $u_i=S_{ii}/\tr(S)\ge0$ that sum to one. For $b>0$ write $\varepsilon_i^2=\varepsilon_i^2\ind\{\varepsilon_i^2\le b\}+\varepsilon_i^2\ind\{\varepsilon_i^2>b\}$ and center each piece. The first weighted sum has conditional variance at most $b^2\max_iu_i$, which tends to zero in probability. The second has conditional mean absolute value at most $2\E[\varepsilon^2\ind\{\varepsilon^2>b\}]$, which is small for large $b$. Hence the weighted sum is $o_p(1)$ and the diagonal part is $o_p(\tr(S))=o_p(n\bar R_n)$.
\end{proof}

\begin{proof}[Proof of Proposition~\ref{prop:defeat}]
$0\le\E[\varepsilon\T S\varepsilon\mid X,U]\le\bar\sigma^2\tr(S)$, so $\varepsilon\T S\varepsilon=o_p(n\bar R_n)$ by Markov's inequality, and $f\T A^2f\le f\T Af=o_p(n\bar R_n)$. Theorem~\ref{thm:cancel}(b) gives the first claim. For the second, $Sy-f=S\varepsilon-Af$, so
\[
\E[\|Sy-f\|^2\mid X,U]=f\T A^2f+\E[\varepsilon\T S^2\varepsilon\mid X,U]\le f\T Af+\bar\sigma^2\tr(S)=o_p(n\bar R_n).\qedhere
\]
\end{proof}

\begin{proof}[Proof of Proposition~\ref{prop:fold}]
The first claim follows by dividing the limits. For the second, $\rho_n=\{R(n')/R(n)\}\{v(n)/v(n')\}\to(n'/n)^{-a}(n'/n)^{b}=(1-1/J)^{b-a}$.
\end{proof}

\begin{proof}[Proof of Proposition~\ref{prop:fisher}]
For $r\sim\N(0,\omega(\vartheta))$ the Fisher information for $\vartheta$ is $\nabla\omega\nabla\omega\T/(2\omega^2)$, and here $\nabla\omega_i=(c_i,1)\T$. The information matrix therefore has entries $\frac12\sum_ia_ic_i^2$, $\frac12\sum_ia_ic_i$ and $\frac12\sum_ia_i$, which gives the determinant. The information for $\theta$ is $\frac12\sum_ia_i\,\E_a[c_i^2]$ when $\sigma^2$ is known and $\frac12\sum_ia_i\Var_a(c_i)$ when it is not. Their ratio is $(1+\kappa^2)/\kappa^2$.
\end{proof}

\begin{proof}[Proof of Proposition~\ref{prop:cover}]
Markov's inequality applied to $e^2/c$ gives
\[
\P(e^2/c>z^2\theta_0)\le\E[e^2/c]/(z^2\theta_0)=\cD/z^2 .
\] If $\E[e^2\mid c]=\theta_0c$, then $\E[e^2/c]=\theta_0$ and $\cD=1$. For the last claim, let $(c,e^2)=(1,1)$ with probability $1-\delta$ and $(h,0)$ otherwise. Then $\theta_0=(1-\delta)/(1-\delta+\delta h)\to0$ as $h\to\infty$, so for large $h$ the first case is not covered and the coverage is $\delta$, which can be made arbitrarily small.
\end{proof}

\begin{proof}[Proof of Lemma~\ref{lem:conf}]
Given the training set the scores $\nu_1,\dots,\nu_{N+1}$ are exchangeable. With $k=\lceil(N+1)(1-\alpha)\rceil\le N$, the event is that $\nu_{N+1}$ is at most the $k$-th smallest of all $N+1$ scores, which has probability at least $k/(N+1)\ge1-\alpha$, with equality when there are no ties. If $k>N$ the claims are trivial.
\end{proof}

\section{Numerical checks with CatBoost}\label{app:checks}
Table~\ref{tab:checks} reports the checks of Section~\ref{sec:cbexact}, run with CatBoost 1.2.10 on one data set from the correlated Friedman design with $n=400$, 200 new inputs and the settings of Section~\ref{sec:num}. CatBoost reported the settings \texttt{boosting\_type=Plain}, \texttt{bootstrap\_type=MVS}, \texttt{boost\_from\_average=True}, \texttt{leaf\_estimation\_method=Newton} and \texttt{l2\_leaf\_reg=3}. The adversarial CatBoost of Section~\ref{sec:acb}, run on inputs from the same design with depth 4, had cross-validated accuracies of 0.84, 0.56, 0.51 and 0.55 in successive rounds. It stopped after the fourth round because the accuracy rose, and it returned the classifier of the third round.

\begin{table}[htbp]\centering\small
\caption{Numerical checks against the CatBoost library. Each entry is a maximum absolute difference; the last three are relative to the largest entry.}\label{tab:checks}
\begin{tabular}{lc}\toprule
Check&Difference\\ \midrule
Starting value of CatBoost equals the mean of $y$&$4.8\times10^{-7}$\\
CatBoost predictions equal the forward pass with fixed splits, at new inputs&$3.3\times10^{-7}$\\
Forward-reverse CatBoost equals $\bar y+z(x)\T MZ\T(y-\bar y\ind)$, at new inputs&$1.8\times10^{-7}$\\
Sweep computation of $z(x)\T Mz(x')$ equals the explicit matrix&$1.5\times10^{-15}$\\
Sweep computation of its diagonal equals the explicit diagonal&$1.5\times10^{-15}$\\
$ZMZ\T=S_b+S_b\T-S_b\T S_b$ at the training points&$1.3\times10^{-15}$\\
\bottomrule\end{tabular}
\end{table}

\section{Additional results}\label{app:more}
This appendix reports the remaining measures computed in the experiments of Section~\ref{sec:num}, for completeness. All use the CatBoost mean, except that Table~\ref{tab:fthdef} also reports BRAT-D.

\begin{table}[htbp]\centering\scriptsize\setlength{\tabcolsep}{3pt}
\caption{Coverage diagnostic $\cD$ of Proposition~\ref{prop:cover} (one for a correct shape) and coverage of $f$ in percent at nominal 90\%, with $\sigma^2$ known, in the third of test inputs with the smallest (``lo'') and largest (``hi'') assumed variance.}\label{tab:diag}
\begin{tabular}{lcccccccccccccc}\toprule
&\multicolumn{6}{c}{$\cD$}&\multicolumn{2}{c}{AF}&\multicolumn{2}{c}{FR}&\multicolumn{2}{c}{VE}&\multicolumn{2}{c}{BE}\\ \cmidrule(lr){2-7}\cmidrule(lr){8-9}\cmidrule(lr){10-11}\cmidrule(lr){12-13}\cmidrule(lr){14-15}
Design&AF&AC&FR&SM&VE&BE&lo&hi&lo&hi&lo&hi&lo&hi\\ \midrule
Friedman, correlated&1.24&1.02&1.05&1.02&3.09&1.28&82&94&88&92&61&97&81&95\\
\quad with $t_3$ noise&1.18&1.04&1.05&1.02&3.23&1.28&83&93&87&91&59&96&81&94\\
\quad with uneven noise&1.24&1.03&1.02&0.99&3.03&1.27&83&95&89&91&62&97&83&94\\
Friedman, independent&1.00&1.00&1.07&1.01&2.87&1.24&91&92&86&92&60&97&81&95\\
Friedman, irrelevant inputs&1.03&1.03&1.07&1.02&2.84&1.22&88&93&86&92&61&97&82&95\\
Sine, independent&1.00&1.03&1.12&1.05&2.81&1.40&89&91&81&91&57&96&73&94\\
Step, correlated&0.95&1.00&0.91&0.95&2.19&0.90&95&89&96&89&80&94&94&91\\
\midrule
\multicolumn{15}{l}{\emph{Plasmode designs on real inputs}}\\
California housing&1.02&1.01&1.14&1.09&3.23&1.30&89&92&84&92&60&95&81&93\\
Wine quality&1.01&0.98&1.01&0.99&2.83&1.29&89&91&89&89&65&96&82&93\\
Abalone&1.19&0.96&1.01&1.02&4.13&1.29&86&91&91&90&60&95&85&93\\
Kin8nm&1.00&0.96&1.04&1.00&2.84&1.24&89&89&85&88&57&96&80&92\\
\bottomrule\end{tabular}
\end{table}

\begin{table}[htbp]\centering\scriptsize\setlength{\tabcolsep}{3pt}
\caption{Further agreement measures for the average assumed covariance over 40 data sets: rank correlation for the shapes not in Table~\ref{tab:geom}, the top-ten capture for AF and SM, and the percent of the energy of each assumed covariance in its own ten leading directions (``concentration''). For comparison, the actual error covariance has 40 to 80\% of its energy in its ten leading directions.}\label{tab:geom2}
\begin{tabular}{lcccccccccccc}\toprule
&\multicolumn{4}{c}{Rank correlation, average shape}&\multicolumn{2}{c}{Top ten}&\multicolumn{6}{c}{Concentration}\\ \cmidrule(lr){2-5}\cmidrule(lr){6-7}\cmidrule(lr){8-13}
Design&AF&RP&LC&AC-FR&AF&SM&AF&AC&FR&SM&VE&BE\\ \midrule
Friedman, correlated&$+0.13$&$+0.18$&$+0.20$&$+0.35$&20&31&8&7&9&28&49&21\\
\quad with $t_3$ noise&$+0.14$&$+0.20$&$+0.19$&$+0.41$&19&29&8&7&9&28&54&22\\
\quad with uneven noise&$+0.14$&$+0.17$&$+0.22$&$+0.30$&19&25&8&7&9&28&53&22\\
Friedman, independent&$+0.16$&$+0.29$&$+0.40$&$+0.44$&21&34&6&7&10&28&48&20\\
Friedman, irrelevant inputs&$-0.06$&$-0.02$&$+0.47$&$+0.40$&21&35&7&6&10&28&48&21\\
Sine, independent&$+0.30$&$+0.41$&$+0.49$&$+0.55$&22&51&6&7&10&30&38&19\\
Step, correlated&$+0.58$&$+0.58$&$+0.62$&$+0.30$&13&22&7&7&9&28&38&27\\
\midrule
\multicolumn{13}{l}{\emph{Plasmode designs on real inputs}}\\
California housing&$-0.07$&$+0.33$&$+0.30$&$+0.44$&13&17&8&9&13&30&47&23\\
Wine quality&$-0.05$&$+0.57$&$+0.48$&$+0.66$&15&17&10&12&11&30&38&22\\
Abalone&$+0.19$&$+0.57$&$+0.21$&$+0.61$&16&21&15&13&14&37&47&25\\
Kin8nm&$+0.09$&$+0.26$&$+0.34$&$+0.36$&9&9&8&6&10&28&47&21\\
\bottomrule\end{tabular}
\end{table}

\begin{table}[htbp]\centering\scriptsize\setlength{\tabcolsep}{3pt}
\caption{Coverage of $f$ in percent at nominal 90\% with the estimated noise variance paired with each shape (Section~\ref{sec:num}), the RP noise estimate, and coverage when $(\theta,\sigma^2)$ are fitted jointly with the AF shape.}\label{tab:estcov}
\begin{tabular}{lccccccccccc}\toprule
&$\hat\sigma^2$&\multicolumn{9}{c}{Coverage of $f$, estimated noise}&Joint\\ \cmidrule(lr){3-11}
Design&RP&Co&AF&RP&AC&AC-FR&FR&SM&VE&BE&fit\\ \midrule
Friedman, correlated&1.29&93&89&77&89&41&89&91&80&88&28\\
\quad with $t_3$ noise&1.30&93&89&77&90&31&89&90&79&88&40\\
\quad with uneven noise&1.38&92&89&74&90&32&89&90&80&88&24\\
Friedman, independent&1.67&95&93&53&85&36&92&93&83&91&50\\
Friedman, irrelevant inputs&1.72&92&89&45&79&4&88&90&79&88&47\\
Sine, independent&2.38&21&21&13&28&0&20&21&18&20&48\\
Step, correlated&1.92&68&67&50&51&0&66&67&63&66&93\\
\midrule
\multicolumn{12}{l}{\emph{Plasmode designs on real inputs}}\\
California housing&1.64&91&90&55&87&75&86&88&77&86&51\\
Wine quality&1.18&92&91&83&90&84&90&91&82&89&62\\
Abalone&1.16&91&88&88&91&84&88&89&76&87&57\\
Kin8nm&0.84&86&84&90&91&85&80&82&72&80&66\\
\bottomrule\end{tabular}
\end{table}

\begin{table}[htbp]\centering\scriptsize
\caption{Coverage in percent of the split conformal intervals of Tables~\ref{tab:conf} and~\ref{tab:realconf} in the third of test points with the narrowest (``n'') and the widest (``w'') intervals. Equal values indicate that the width tracks the conditional spread of the response.}\label{tab:thirds}
\begin{tabular}{lcccccccc}\toprule
&\multicolumn{2}{c}{FR}&\multicolumn{2}{c}{VE}&\multicolumn{2}{c}{BE}&\multicolumn{2}{c}{AR}\\ \cmidrule(lr){2-3}\cmidrule(lr){4-5}\cmidrule(lr){6-7}\cmidrule(lr){8-9}
Design&n&w&n&w&n&w&n&w\\ \midrule
Friedman, correlated&89&91&86&96&87&93&85&94\\
\quad with $t_3$ noise&90&90&86&94&89&92&86&94\\
\quad with uneven noise&91&87&89&94&92&89&90&91\\
Friedman, independent&88&92&84&97&86&93&85&94\\
Friedman, irrelevant inputs&88&91&85&95&87&92&84&95\\
Sine, independent&90&89&89&91&89&90&84&95\\
Step, correlated&91&88&87&92&91&87&87&93\\
\midrule
\multicolumn{9}{l}{\emph{Plasmode designs on real inputs}}\\
California housing&91&91&87&94&89&91&87&94\\
Wine quality&90&91&87&94&89&92&86&95\\
Abalone&92&90&90&92&91&91&87&93\\
Kin8nm&92&89&86&96&89&92&88&93\\
\midrule
\multicolumn{9}{l}{\emph{Real responses}}\\
California housing&93&87&89&92&94&86&89&90\\
Wine quality&90&90&88&94&90&91&88&93\\
Abalone&94&87&91&91&95&86&90&90\\
Kin8nm&90&91&82&97&88&92&89&92\\
\bottomrule\end{tabular}
\end{table}

\begin{table}[htbp]\centering\scriptsize\setlength{\tabcolsep}{2.5pt}
\caption{Comparison with BRAT-D of \citet{fang2025} with the settings of their coverage experiments (200 rounds, depth 4, $\lambda=0.6$, dropout rate 0.3, subsampling rate 0.8). Columns as in Table~\ref{tab:fth}.}\label{tab:fthdef}
\begin{tabular}{lccccccccccccc}\toprule
&\multicolumn{2}{c}{RMSE}&Bias&Var/&\multicolumn{2}{c}{Rank}&\multicolumn{3}{c}{Coverage of $f$}&\multicolumn{2}{c}{Regions}&\multicolumn{2}{c}{Score}\\ \cmidrule(lr){2-3}\cmidrule(lr){6-7}\cmidrule(lr){8-10}\cmidrule(lr){11-12}\cmidrule(lr){13-14}
Design&CB&BD&BD&MSE&FR&BD&FR&BD&BD adj.&FR&BD&FR&BD\\ \midrule
Friedman, correlated&$\mathbf{0.79}$&1.70&74&0.02&$\mathbf{+0.41}$&$+0.10$&89&21&21&85&40&$\mathbf{-0.1}$&$+55.9$\\
\quad with $t_3$ noise&$\mathbf{0.79}$&1.72&74&0.02&$\mathbf{+0.44}$&$+0.12$&89&21&20&86&39&$\mathbf{-1.1}$&$+54.2$\\
\quad with uneven noise&$\mathbf{0.81}$&1.70&74&0.02&$\mathbf{+0.49}$&$+0.12$&89&20&20&86&36&$\mathbf{-2.4}$&$+48.7$\\
Friedman, independent&$\mathbf{0.86}$&2.30&81&0.02&$\mathbf{+0.49}$&$-0.05$&92&17&17&93&45&$\mathbf{-0.2}$&$+92.3$\\
Friedman, irrelevant inputs&$\mathbf{0.85}$&2.30&81&0.02&$\mathbf{+0.54}$&$-0.04$&88&18&17&78&43&$\mathbf{-1.1}$&$+89.3$\\
Sine, independent&$\mathbf{0.59}$&0.86&59&0.04&$\mathbf{+0.51}$&$-0.24$&20&28&27&20&81&$\mathbf{+0.6}$&$+12.2$\\
Step, correlated&$\mathbf{0.91}$&1.17&61&0.04&$+0.48$&$\mathbf{+0.57}$&66&73&69&62&69&$\mathbf{-1.6}$&$+22.0$\\
\midrule
\multicolumn{14}{l}{\emph{Plasmode designs on real inputs}}\\
California housing&$\mathbf{0.84}$&1.21&80&0.02&$\mathbf{+0.43}$&$+0.26$&86&21&20&92&64&$\mathbf{-0.8}$&$+16.2$\\
Wine quality&$\mathbf{0.63}$&$\mathbf{0.63}$&76&0.04&$\mathbf{+0.67}$&$+0.27$&90&27&26&86&74&$\mathbf{-0.4}$&$+0.9$\\
Abalone&$\mathbf{0.61}$&0.63&65&0.07&$\mathbf{+0.59}$&$+0.26$&88&33&32&78&73&$\mathbf{-1.0}$&$-0.3$\\
Kin8nm&$\mathbf{1.49}$&1.83&88&0.01&$\mathbf{+0.35}$&$+0.09$&80&16&15&87&52&$\mathbf{-2.3}$&$+13.0$\\
\bottomrule\end{tabular}
\end{table}

\end{document}